\documentclass[11pt]{article}
\usepackage[margin=1in]{geometry}
\usepackage[T1]{fontenc}
\usepackage[utf8]{inputenc}
\usepackage{lmodern,microtype}
\usepackage{graphicx,subcaption,float,booktabs,array,enumitem}
\usepackage{xcolor}
\usepackage[colorlinks=true,allcolors=blue]{hyperref}
\usepackage{natbib}
\usepackage{url}
\definecolor{mentorred}{RGB}{175,15,25}

\title{Designing a Rigid-Panel Robot Mouth \\for Animation
and Practical Effects}
\author{Isabel Whelchel\\Texas A\&M University\\x\_R2-D3@tamu.edu}
\date{December 1, 2026}
\begin{document}
\maketitle
\begin{abstract}
Robot characters in animation and film are often made expressive by letting their faces bend like flesh, contradicting the rigid materials they are built from. Animatronics have a similar limitation: most rely on a flexible skin stretched over their mechanisms, and without it they can show little emotion. This project presents the design, fabrication, and testing of a fully hard-surface, 3D-printable animatronic mouth capable of producing readable human visemes and expressions without the use of flexible skin or deformable materials. The solution takes inspiration from everyday machines like escalators and airport baggage carousels, where rigid panels move along a flexible base to create curved shapes without bending themselves. Applying this idea, an existing open-source animatronic mouth was redesigned to give the lips more independent movement. The design was then 3D-printed, assembled, and animated. In testing, it produced many of the basic mouth shapes needed for speech, along with clear expressions such as smiling and snarling. Some visemes, particularly those that depend on a tongue, remain difficult to reproduce and point to improvements in future work. Overall, the project shows that a robot character built only from hard parts can communicate speech and emotion convincingly without breaking the physical rules of its design. With further refinement, the same approach could bring more believable robot characters to both the screen and live performance.
\end{abstract}


\section{Introduction}

Through the years animation has allowed us to visualize the impossible, whether it be talking animals or bringing to life an otherwise inanimate object, such as a robot. The problem with robots is that by nature, they are stiff and non expressive, therefore difficult for the audience to relate to. This issue can be easily solved in animation through the inclusion of goofy smiles, squinting eyes and furrowing brows but ultimately by including these things, you are forcing the mechanical to become organic. The challenge then is to find a way to allow a robot character to be expressive while still abiding by its mechanical and material limitations. Designing a 3D printable expressive mouth using only hard surfaces will help solve the issue of unrealistic material bending in robot characters seen in films and animation.

One of the first things I thought about when beginning this project was my central question, that being; Can a robot character have a human-like mouth without any material bending? What this means is that a mouth design for a robot character must meet three conditions:
\begin{itemize}
    \item The mouth must be made using hard-surface or rigid materials only. 
    \item The mouth must be able to replicate human visemes convincingly.
    \item The mouth must be dual-functional, functioning both in animation software and in the physical world.
\end{itemize}

 Hard-surface materials refer to materials, such as metal or hard plastic, that if flexed like rubber or cloth would break and become non-functional. Human mouth visemes refer to the shapes the human lips create when pronouncing specific sounds such as “fuh”, “buh”, “lah” and “ooh” rather than the sounds themselves. These shapes would need to be replicated convincingly to allow a viewer to believe these sounds were originating from the robot mouth. Lastly, dual-functional refers to the goal of allowing the mouth design to function in the physical world as well as digitally, since it is quite easy to “cheat the camera” in animation software by only showing one angle of an object to the audience. This real world application would also ensure that the design adheres to the hard-surface material requirement mentioned previously.

\section{Previous Work and Technical Context}

In the past, many animated characters were brought to life through the use of costumes and puppetry, but in modern times these characters are recreated through the use of animatronics. One could argue that puppetry and animatronics are one and the same, but looking deeper proves this to be not true. Puppets require human intervention in order to function while animatronics are fully autonomous save for the occasional repair \citep{perjurer}. 

\begin{figure}[htbp!]
    \centering
    \includegraphics[width=0.99\textwidth]{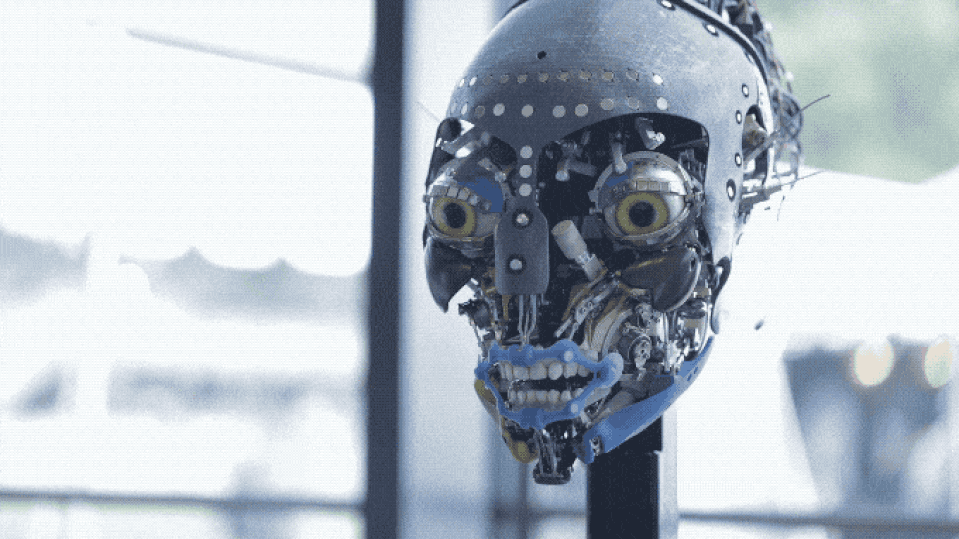}
    \caption{Na'vi Shaman head, courtesy of Disney Imagineering}
    \label{fig:disney}
\end{figure}

One of the reasons animatronics were created was to solve the issue of a human performer being unable to repeat the exact same set of movements for hours on end. As noted by Walt Disney; ``\ldots we operate fifteen hours a day and these shows must go on!'' \citep[414]{watts}. Unfortunately, this creates a big challenge as by removing humans you are also removing the life-like movements and expressiveness of the human performance. To solve this, engineers have worked tirelessly to improve upon the functionality of the parts used in animatronics such as the fluidity and precision of servo motors. Seen in Fig.~\ref{fig:disney} is the head of Disney's ``Na'vi Shaman'' animatronic, which is widely considered one of the most advanced animatronics to date due to its extremely fluid movements. 

One of the ways to increase the realism in an animatronic is through the combined use of technology and mechanics, otherwise known as mechatronics. ``Mechatronics allows for the incorporation of advanced robotics into creature design, which can simulate muscle movement and facial expressions more naturally and with greater control\ldots designers can program creatures to perform complex sequences of actions that can be adjusted and repeated with high precision.'' \citep[2]{hilal}. 

Animatronics can be used outside of a live performance setting as well and can provide benefits film production. As quoted by Riham Hilal et al. ``This programmability also enhances the safety and repeatability of complex scenes, reducing the need for retakes and decreasing production costs'' \citep[2]{hilal}. However, most studios opt to use computer generated characters in their films rather than full animatronics.

\begin{figure}[htbp!]
    \centering
    \begin{subfigure}{0.48\textwidth}
        \centering
        \includegraphics[width=\textwidth]{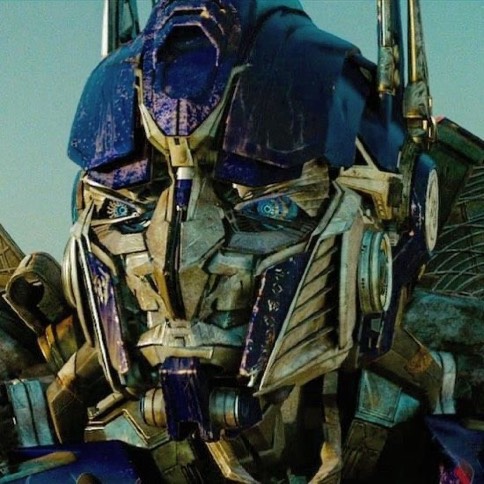}
    \end{subfigure}
    \hfill
    \begin{subfigure}{0.48\textwidth}
        \centering
        \includegraphics[width=\textwidth]{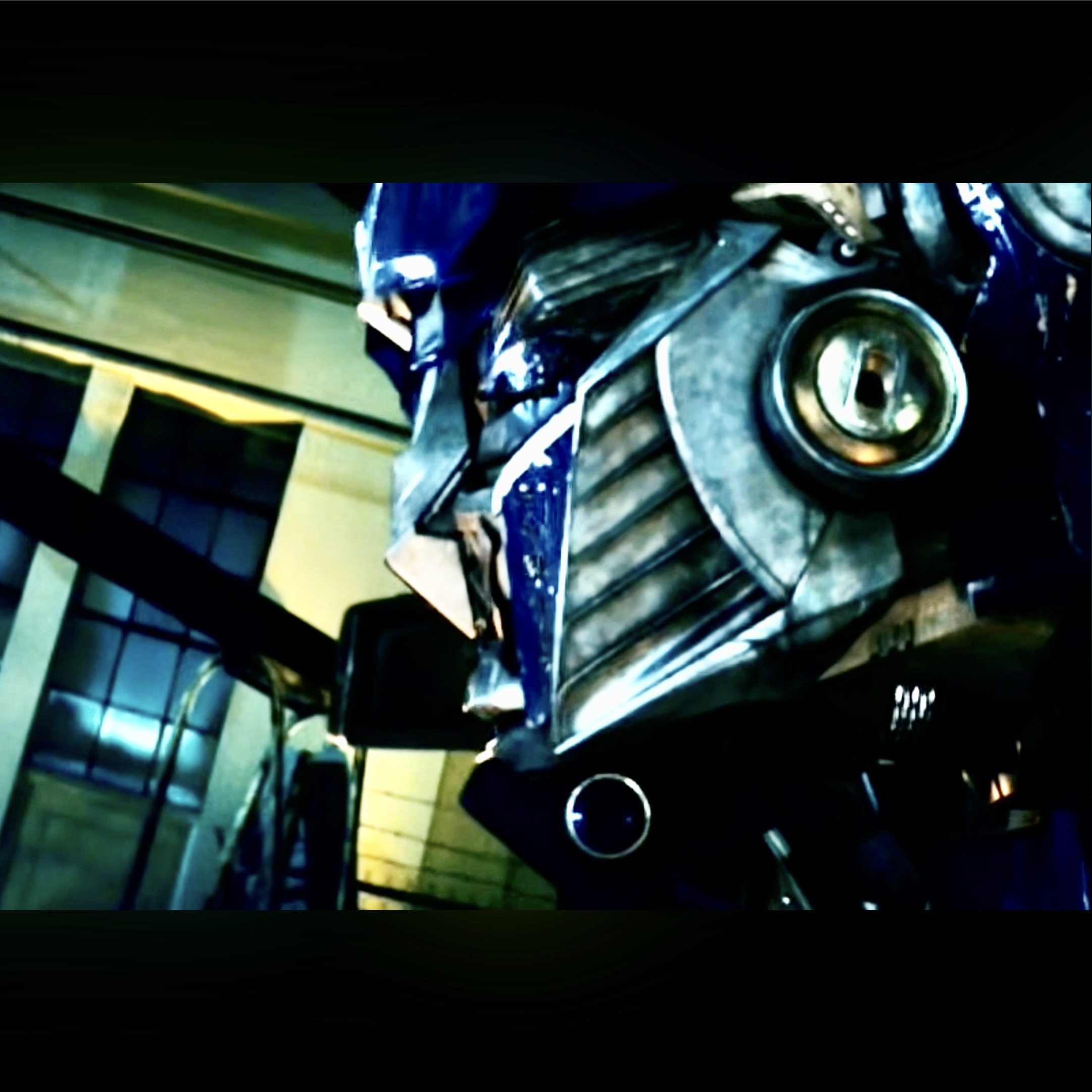}
    \end{subfigure}
    
    \caption{Optimus Prime front and side views, \textit{Transformers} 2007}
    \label{fig:optimus}
\end{figure}

There are many instances of hard surface robot characters seen in films, both animated and live action, but very few designs dare to tackle the use of a robotic mouth. One such outlier however, includes Michael Bay's ``Transformers'' (Fig.~\ref{fig:optimus}) in which the characters can transform from automobiles into their complex robotic forms using parts from their chosen vehicle form. As if this wasn't already complicated enough, most of the ``autobots'' as they are referred to, have fully articulating faces as noted in the Creative Bloq article ``The Making of Transformers''; ``\ldots Optimus Prime has a completely articulating face and a speaking role. In the cartoon series, he had a battle mask that he spoke through, but [the director] felt it was important for this character to connect with\ldots the audience. To care about him and have him deliver an emotional performance, we needed to see his entire face.'' \citep{creativebloq}. 

To solve this, the article claims that the modeling team had to break down the autobot's face into individual parts and ``created sliding pieces for the cheeks and jaws, multi-segmented parts for the lips, and a turbine system for the eyes that turned to simulate pupils dilating.'' \citep{creativebloq}. One of the issues with this claim however, is that there is no definitive way to ensure that these pieces are actually sliding past one another rather than just being a trick of the camera or computer software used in the animation of these robots, and upon closer scrutiny, this is exactly the case. These ``sliding pieces'' and ``multi-segmented lips'' are not actually sliding past one another believably but rather bending and deforming, breaking the illusion that these robots are truly made of hard metallic parts found in vehicles. How then does one ensure that material rules of the physical world are not broken, accidentally or otherwise, in the digital realm? One solution to this would be to create a physical version of said robot character as an animatronic and see if it is both mechanically functional and convincing in its ability to perform basic human mouth shapes.

\subsection{Technical Context}

To best understand how to give emotion to a mechanical face not designed for such expression, one must of course look to the human face and its infinite intricacies. There are two main muscle groups in the human face, the upper group and the lower group \citep[18]{Waters}. For the purposes of this project, we will only focus on the lower group, which is responsible for the movement of the mouth. In total, there are eighteen muscles connected to the mouth that each perform a different function, be it upward and downward movements, horizontal movements, or angular movements \citep[19]{Waters}.

\begin{figure}[htbp!]
    \centering
    \includegraphics[width=0.99\textwidth]{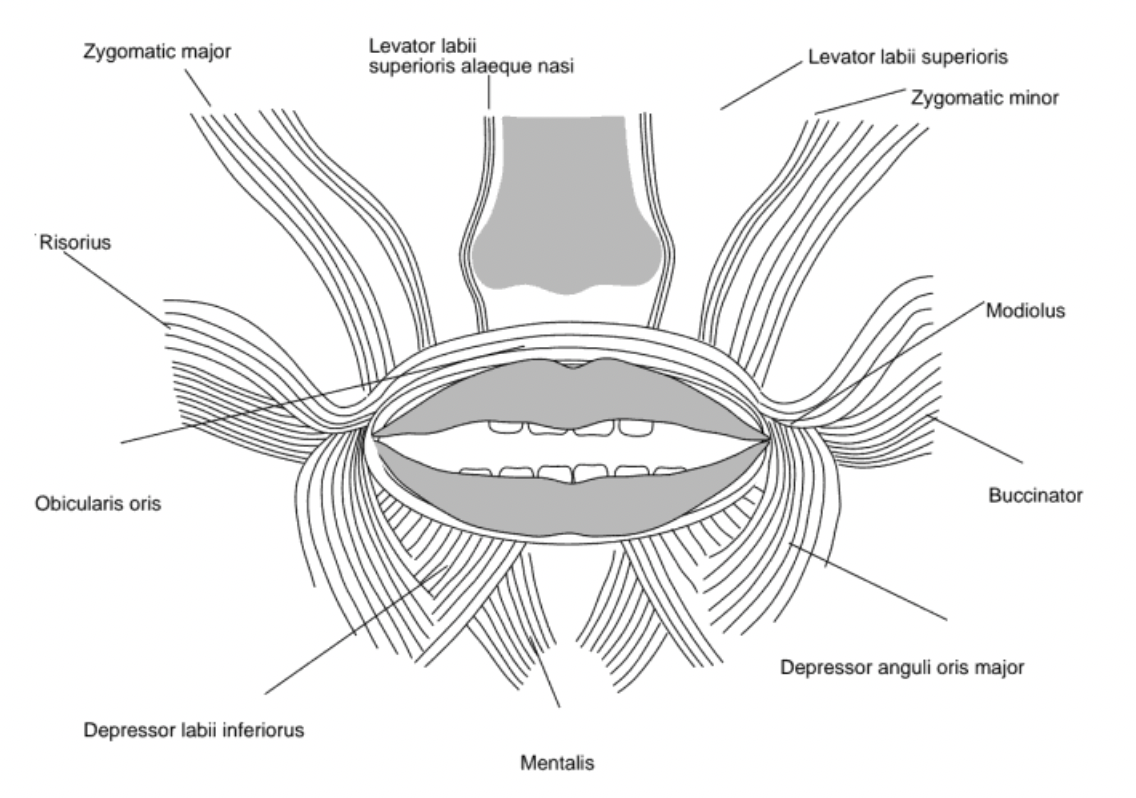}
    \caption{Courtesy of Kieth Waters and Frederic I. Parke}
    \label{fig:muscles}
\end{figure}

\begin{figure}[htbp!]
    \centering
    \includegraphics[width=0.99\textwidth]{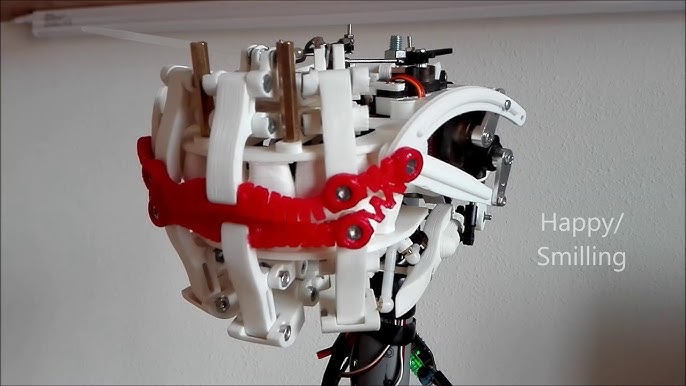}
    \caption{Robot Mouth by TheDutchEdition}
    \label{fig:dutch}
\end{figure}

The \textit{orbicularis oris} is the large, sphincter type muscle making up the lips and it is contorted and stretched using the rest of the ten muscles surrounding it as seen in Fig.~\ref{fig:muscles}. This type of movement could be replicated using a flexible rubber band type structure attached to various actuators that pull the band in the desired direction, much like TheDutchEdition's animatronic mouth as seen in Fig.~\ref{fig:dutch} \citep{dutch}. In this way, the actuators would function as the muscles attached to the \textit{orbicularis oris}, and in fact, many modern day animatronics that replicate the human face do just this to create the expressions and visemes needed for their performances. The issue here is that these animatronics are then covered with a flexible silicone skin, and without this skin, these expressions become difficult, if not out right impossible to identify. 

Ironically, in the pursuit to create an animatronic to appear more life like, we have circled back around to our initial problem of organic bending occurring in a mechanical structure. In this instance, the mechanics themselves are not bending but rather controlling a flexible skin overlaid on the top in order to replicate how muscles move skin in reality. Obviously, metal or plastic cannot bend in the same way a silicone skin could, so the problem becomes a bit more complex than just having mechanics deform a flexible structure.

Of course, replicating the human face in its entirety is an extremely dangerous design choice due to the risk and eventual encounter with the uncanny valley. The uncanny valley is a phenomena that produces a feeling of disgust, unease or fear to the viewer due in part to the ``almost but not quite'' human properties. This can be mitigated or avoided altogether by stylizing and exaggerating the character's features, which is often used in animation through the use of squash and stretch and exaggeration, two of the twelve principles of animation according to ``The Illusion of Life''\citep{illusion}. Another method of mitigating the uncanny valley is by avoiding using the human form entirely in a character's design. The further something looks to being human, the less likely it is to appear uncanny. How then do we incorporate the necessary and detailed elements of realistic human mouth shapes while keeping the animatronic design out of the uncanny valley?

\begin{figure}[htbp!]
    \centering
    \includegraphics[width=1\textwidth]{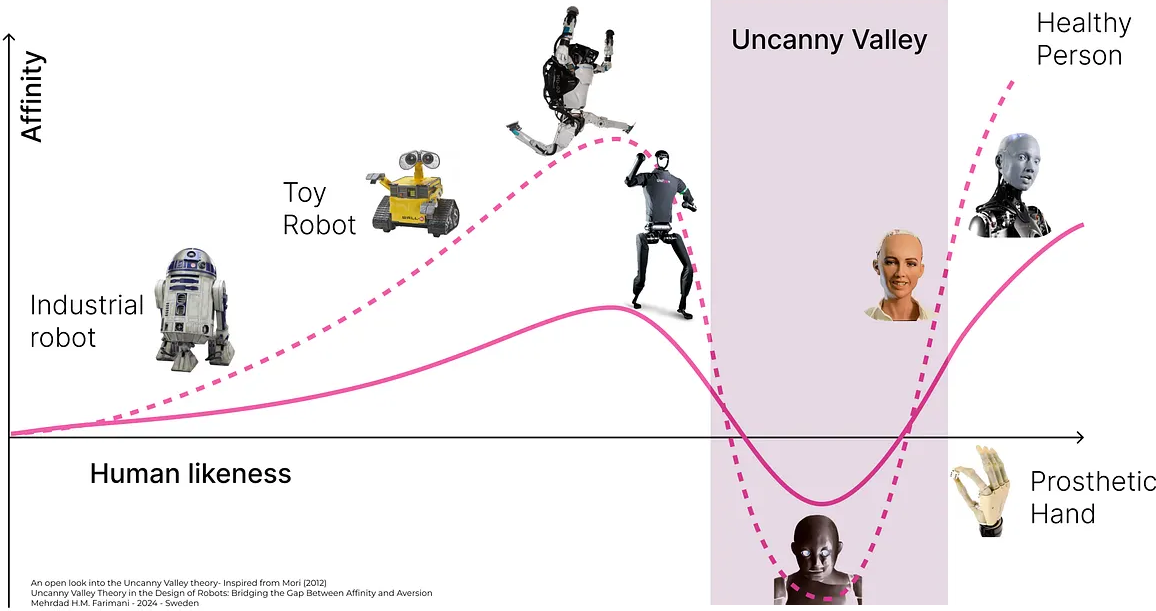}
    \caption{Courtesy of Mehrdad H.M. Farimani, 2024, Sweden }
    \label{fig:uncanny}
\end{figure}

\subsection{Robotic Faces and Human Empathy}

\begin{figure}[htbp!]
    \centering
    \includegraphics[width=0.9\textwidth]{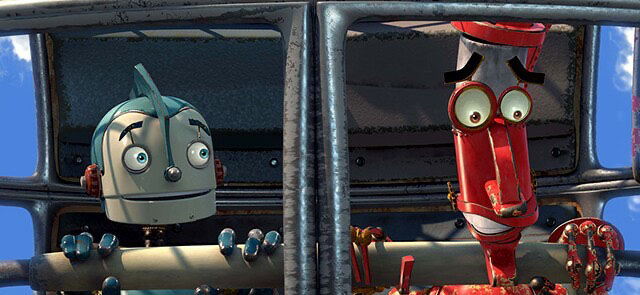}
    \caption{Blue Sky's \textit{Robots}, 2009}
    \label{fig:robots}
\end{figure}

One of the many benefits to using a robot character are the many different shapes and forms it could take on, ranging from a one-to-one replication of the human creator or to a strictly functional mass of servos and sensors. Typically in animation and film, robots have been portrayed as humanoid with a few stylistic differences in the faces as shown in Fig.~\ref{fig:robots}. Many designs ditch the face altogether and choose to portray emotion through only the robot's eyes. This design choice could be due to the belief that audiences only empathize with characters they can relate to visually however, there are a few notable outlying robots that can easily disprove this notion.

\begin{figure}[htbp!]
    \centering
    \includegraphics[width=0.99\textwidth]{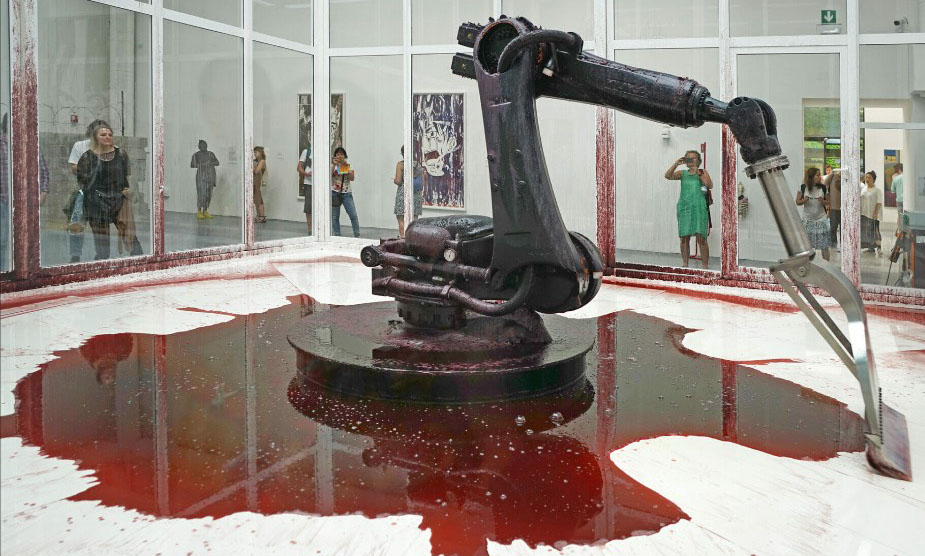}
    \caption{``Can't Help Myself'' by Sun Yuan and Peng Yu}
    \label{fig:canthelp}
\end{figure}

One such example includes the robotic arm in the art piece ``Can't Help Myself'' by Sun Yuan and Peng Yu seen in Fig ~\ref{fig:canthelp}. In this art exhibition an ``\ldots industrial robot, [created] to dance for curious onlookers, was simultaneously set with the impossible task of keeping itself alive while leaking the very fluid it needed to complete its tasks'' \citep{johnson}, this fluid being hydraulic fluid. As time passed on the robot's dancing ceased and all energy was spent trying to retain the hydraulic fluid, until eventually the fluid leaked faster than the robot could contain it causing the robot to ``die'' as a result. This art piece resonated deeply with its many onlookers causing many to empathize with the robot and its desperate attempts of sweeping blood colored hydraulic fluid back to itself in order to ``stay alive''. 

Interestingly, there is nothing even remotely human about this robot's design as seen in Fig.~\ref{fig:canthelp} and yet, the audience was able to relate to this character even without humanoid similarities. However, for the purposes of this project, the issue with creating a robot that is so ``bare bones'' regarding recognizable human features is the lack of logical placement and reasoning for a mouth. While it succeeds in its avoidance of the uncanny valley, to properly demonstrate the functionality of a robotic mouth, the design needs to at minimum have a recognizable face.

Another example of an empathetic, non-humanoid character includes the iconic robot R2-D2 from the Star Wars franchise. This ``droid'', as is referred to in the films, balances both mechanical and relatable features quite brilliantly. While most of this droid's emotional expression comes from the sounds he makes, the audience can still infer a face in amongst the mechanical sensors and lights located on the dome of the droid and as such, a sympathetic character is born. An ``eye'' can be seen in the large, blue framed sensor on the front of the dome, a ``nose'' in the scope like projector offset to the side of the dome, and even a mouth could be envisioned directly below the framed sensor.

The human brain is able to take a collection of lifeless mechanical parts and combine them into an anthropomorphized creature. This then begs several questions; What would happen if this so distinctly non humanoid face was given human expression? Would this be the perfect combination of recognizable human expression and non-human characteristics to avoid the uncanny valley, or would this addition be too unnatural and cause the viewer to reject the once accepted character design? The only true way to answer these questions is to begin to design a robot that combines both of these features.

\section{Methodology: Mechanical Design}

So far, we've learned that most animatronics are designed with the intent to replicate human motion by replacing the muscles needed to move flexible skin. Without the skin, minimal to no emotion can be effectively communicated. Is it even possible to create a mouth out of non-flexible surfaces? What would such a thing look like?

\begin{figure}[htbp!]
    \centering
    \begin{subfigure}{0.44\textwidth}
        \centering
        \includegraphics[width=\textwidth]{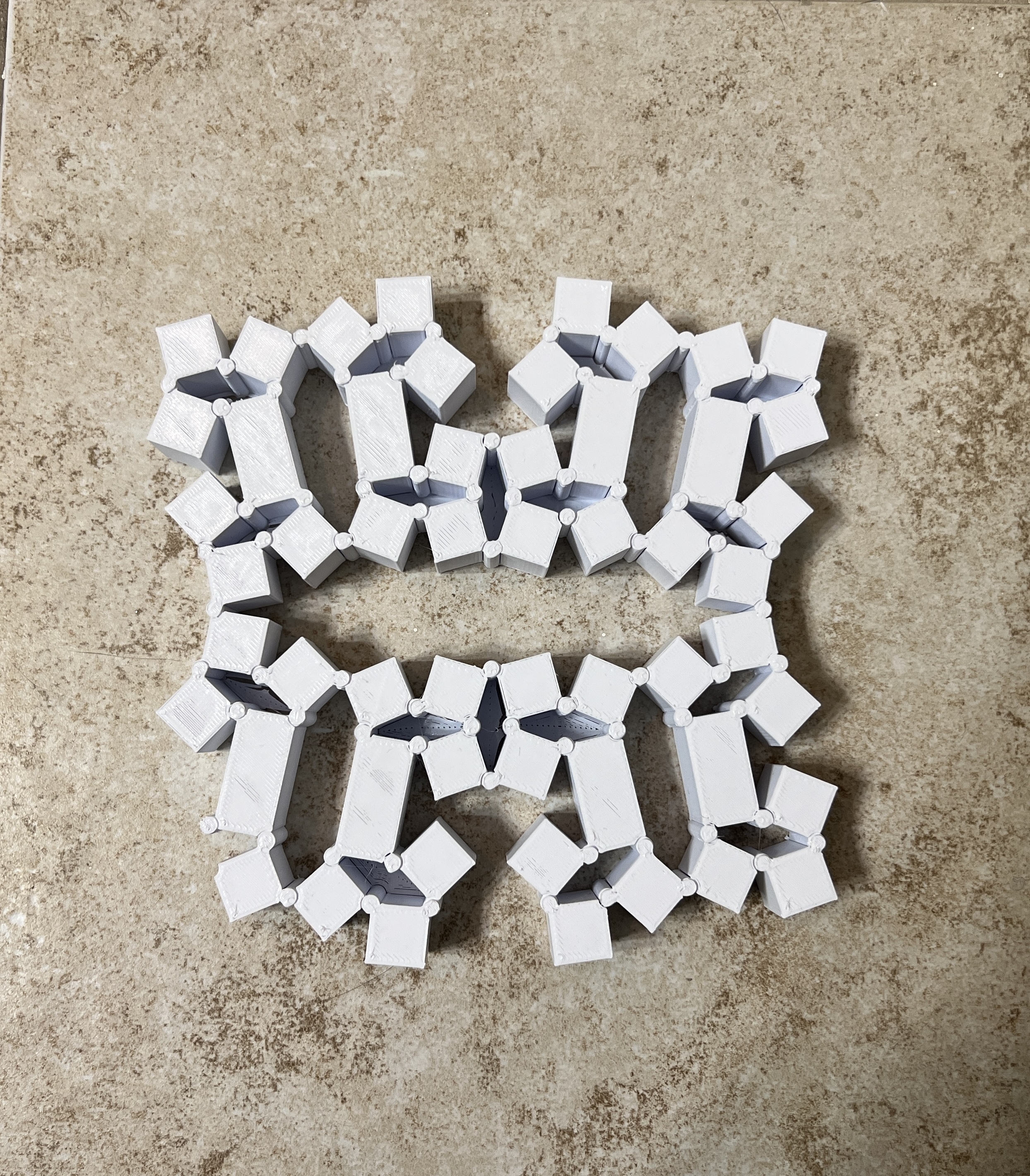}
    \end{subfigure}
    \hfill
    \begin{subfigure}{0.55\textwidth}
        \centering
        \includegraphics[width=\textwidth]{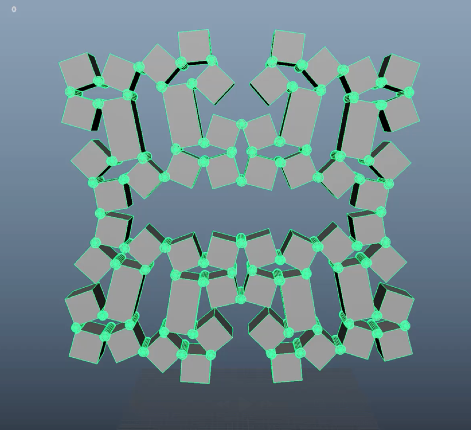}
    \end{subfigure}
    \hfill
    \begin{subfigure}{0.995\textwidth}
        \centering
        \includegraphics[width=\textwidth]{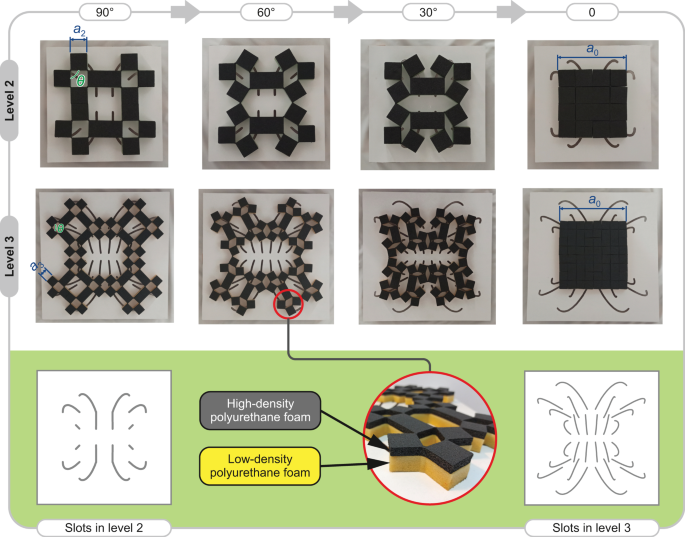}
    \end{subfigure}
    
    \caption{Auxetic Mouth Creation Attempt and Design Source, Whelchel, Jalali et al.}
    \label{fig:auxetic}
\end{figure}

One example can be found through the use of auxetic hinges. According to Jalali et al., auxetics or auxetic behavior is the property of a structure that grows thicker when stretched as opposed to growing thinner like a typical material such as plastic or metal \citep{jalali}. When combined together in the correct arrangement, these hinges can form a shape looks and functions similar to a mouth as seen in Fig.~\ref{fig:auxetic}. I attempted to create one of these structures using Autodesk Maya and 3D printed it to test its ability to form human mouth shapes, or visemes. Unfortunately, I quickly discovered that this structure could not be used for replicating speech realistically. The auxetic structure is only really able to move in two directions, one stretching motion and one retracting motion, which results in the middle hole creating a shape similar to a human mouth making an ``o'' shape. Because of this limited motion, we lose many of the mouth shapes needed for proper human speech, ultimately restricting the animatronic to puppet like motions of just opening and closing its mouth. Since one of the goals of this project is to recreate human mouth visemes, the use of an auxetic hinge for a mouth structure had to be scrapped, and more research was conducted to find an alternative.

\begin{figure}[htbp!]
    \centering
    \begin{subfigure}{0.49\textwidth}
        \centering
        \includegraphics[width=\textwidth]{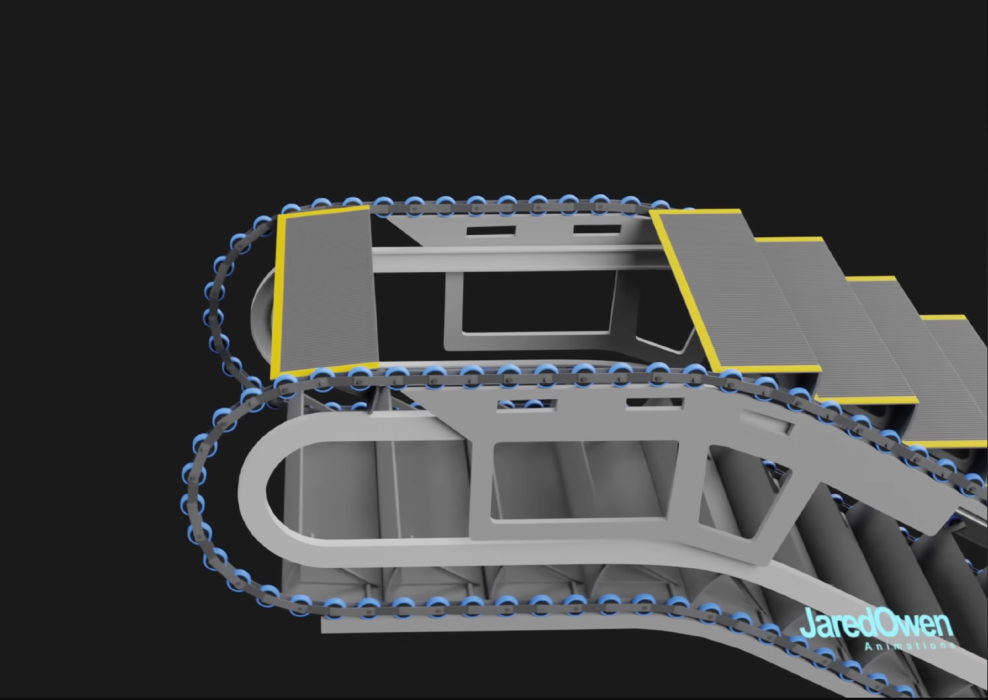}
    \end{subfigure}
    \hfill
    \begin{subfigure}{0.49\textwidth}
        \centering
        \includegraphics[width=\textwidth]{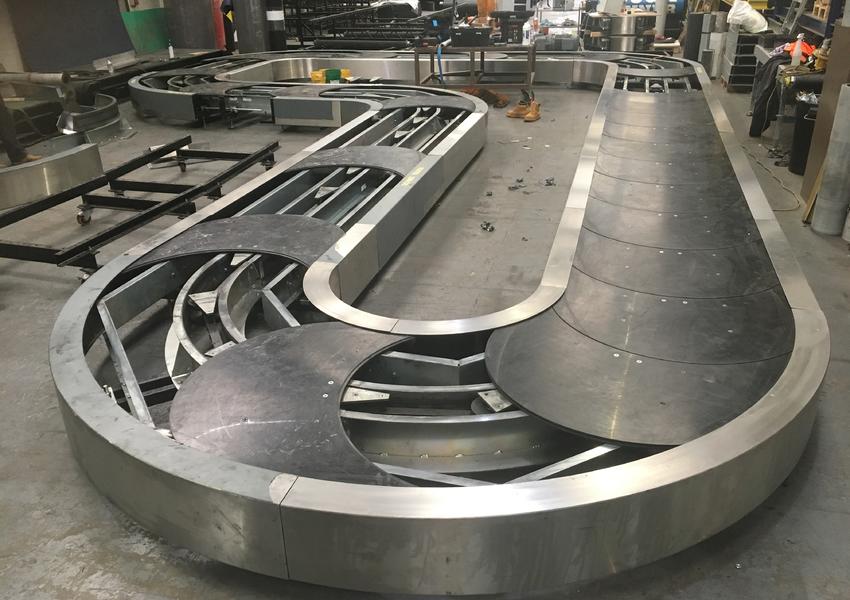}
    \end{subfigure}
    
    \caption{Escalator Interior Breakdown, Jared Owen - Conveyor Belt Interior}
    \label{fig:escalator}
\end{figure}

After much pondering, it occurred to me that I had actually seen a flexible metallic structure in everyday life. As the daughter of a pilot I have been to many an airport in my life. One of the most notable features of airports, aside from the airplanes themselves, are the many moving walkways, escalators and baggage carousels used to transport people and belongings throughout the facility. Airport baggage carousels are a perfect example of a hard surface ``bending'' to form curvilinear shapes. According to a technical brochure by Material Handling Systems s.r.l., this is achieved through the use of a belt on a track that the metal plates attach to \citep{mhssrl}. This same function can also be seen in other mechanical structures such as escalators and moving walkways. A video by Jared Owen details how each step of an escalator is angled so that they can slide past each other to form the flat, stepped shapes of the escalator steps seen in Fig.~\ref{fig:escalator}. Once the escalator steps reach the top, their specialized shape allows them to slide past each other to be flattened again, and a flexible guide chain that the steps are attached to loops them underneath the structure and back to the start \citep{owen}. 

By having a flexible material underneath the hard surfaces to do all the necessary bending, mouth shapes could be formed the same way an airport carousel functions. The panels would slide past each other and be configured into a curvilinear shape without the material itself having to bend.

\section{Implementation and Fabrication}

Now that we have confirmation of a functioning ``flexible'' metallic structure, we can begin designing an animatronic mouth that combines the functions of mechanics and human visemes. Traditionally, manufactured parts and robotic designs are constructed in what is known as CAD software, or computer aided design. However, it is worth noting that 3D modeling softwares such as Autodesk's Maya as well as Maxon's ZBrush are both perfectly capable of hard-surface modeling and even allow for more design choice freedom. 

The main difference in these two types of softwares has to do with the precise measurements involved in the crafting of parts, with 3D modeling softwares providing less numerical accuracy and real-world application. CAD is used for engineering and architectural design, it focuses on the technical and functional aspects of design ~\citep[7]{szalapaj}. Whereas 3D modeling refers to the digital sculpting tools used in gaming, film, and virtual reality, these tools focus on allowing the designer to have more creative freedom and create forms that otherwise would not be possible in the physical realm `\citep[72]{sobota}. 

\begin{figure}[htb!]
    \centering
    \begin{minipage}{0.49\textwidth}
        \centering
        \includegraphics[width=\textwidth]{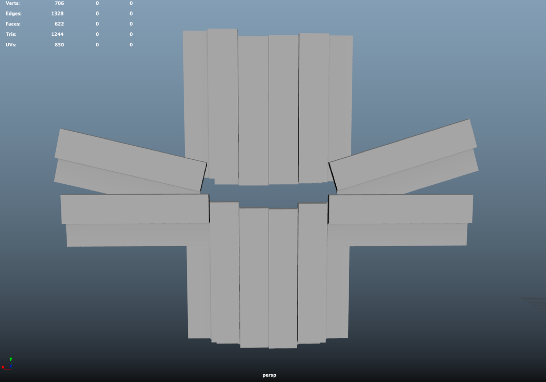}
    \end{minipage}
    \hfill
    \begin{minipage}{0.49\textwidth}
        \centering
        \includegraphics[width=\textwidth]{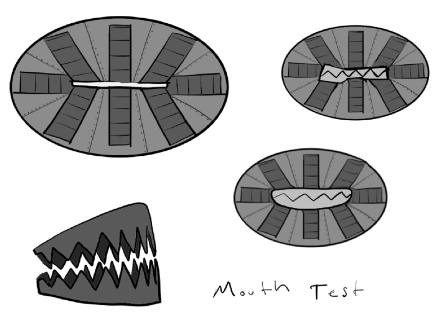}
    \end{minipage}

    \vspace{0.6em}

    \begin{minipage}{0.465\textwidth}
        \centering
        \includegraphics[width=\textwidth]{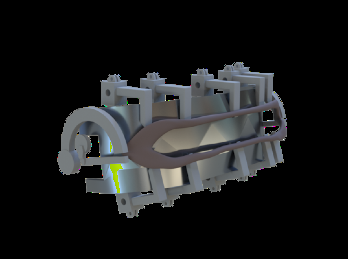}
    \end{minipage}
    \hfill
    \begin{minipage}{0.5\textwidth}
        \centering
        \includegraphics[width=\textwidth]{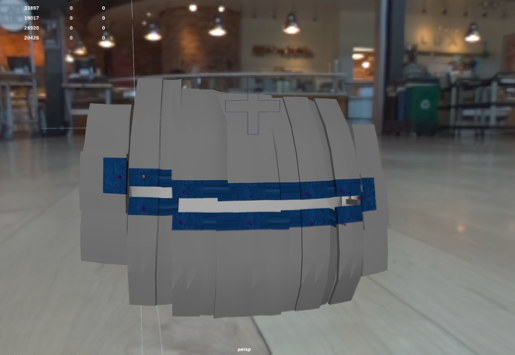}
    \end{minipage}

    \caption{Initial Designs and Testing in Maya}
    \label{fig:maya}
\end{figure}

Preliminary designs and iterations could be made in 3D modeling software to get things started, but the final design must be made using CAD software to ensure technical precision, especially so since the design will be made to be 3D printed. Additionally, CAD softwares have tools included within them to help prepare the design for printing and manufacturing. Unfortunately, there are a great number of CAD softwares available to choose from, so it becomes quite difficult to determine which one will work best for the particular type of project being constructed. In my case, I initially began my design process in Autodesk Maya due to preliminary knowledge and familiarity to the program as seen in Fig.~\ref{fig:maya}, however I needed a software that could help me reconstruct my design to function mechanically.

Having heard that Autodesk's AutoCAD was the best CAD software to use, I began the endeavor of learning this software. I then realized halfway through the series of courses I was taking on LinkedIn Learning, that there was more than one kind of CAD software version, namely a 2D version for architecture blueprints and a 3D version for manufacturing. AutoCAD unfortunately was designed with architectural blueprints in mind, and as such its 3D modeling capabilities were extremely limited and only used in the visualization of the 2D elements. After doing a bit more research, I then decided to go with Autodesk's Fusion, or Fusion360 as it was formerly called, due to its relatively simple interface, its ability to animate the finished model, and slight similarity to Maya in regards to the toolset available for design.

\subsection{Existing open-source mouth mechanism}

One of the biggest hiccups in the design process was my lack of engineering and robotics knowledge. While I had experience with a Lego Mindstorms robotics kit as an elective in middle school, this kit more so focused on how to code the robot to perform specific actions rather than how to design the robot itself. I did however have a solid background in 3D modeling and experience in puppetry, so I knew how these parts needed to function, I just didn't know how to connect them together to form one cohesive piece. In the interest of time, I decided to try and find an animatronic mouth that was simple enough in its design to allow for easy modification, and while browsing YouTube videos in my free time I found this exact thing.

\begin{figure}[htbp!]
    \centering
    \includegraphics[width=0.99\textwidth]{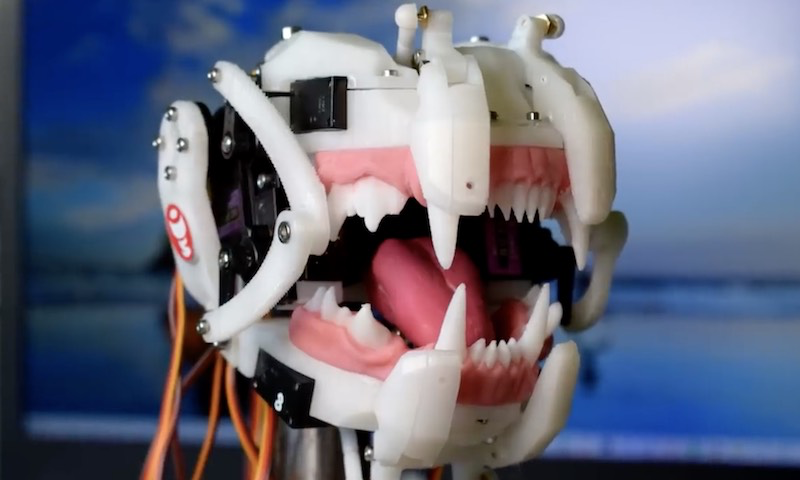}
    \caption{Will Cogley's Animatronic Mouth}
    \label{fig:cogley}
\end{figure}

Will Cogley has a YouTube channel under his own name that features his many animatronic designs and experimentations, one of which is an animatronic mouth seen in Fig.~\ref{fig:cogley}. In his video ``Developing an Animatronic Mouth Mechanism'', he lists his many inspirations for the design he chose, one of which being the aforementioned animatronic mouth by TheDutchEdition \citep{cogley1} seen earlier in Fig.~\ref{fig:dutch}. The reason TheDutchEdition's animatronic mouth was not chosen for the starting point of my design was due to the lack of documentation on the mouth and its design aside from the initial video it was featured in. Will Cogley conversely, keeps most, if not all of his designs ``open source'' or freely available for public use and modification, and actively encourages his viewers to do just this with guides, instructions and even shopping lists of items needed to complete the build \citep{cogley3}. So now with a good baseline to start with, it was time to find a CAD software that would allow me to modify this design to fit what I needed.

\subsection{Baseline and design changes}

One of the basis for my preliminary designs was the idea of attaching a mouth to a robot with a dome shaped head. In theory, the dome would go over top of the mouth mechanism and hide the main structure while the sliding panels of the mouth would be seen through a hole cut into the side of the dome. Very quickly it became apparent that one of the main issues I had to solve was how to make Will Cogley's animatronic, which was designed to mimic the elongated snout of a cat's mouth, work for the rounded dome shape my design had been based on \citep{cogley1}. 

\begin{figure}[htbp!]
    \centering
    \includegraphics[width=0.9\textwidth]{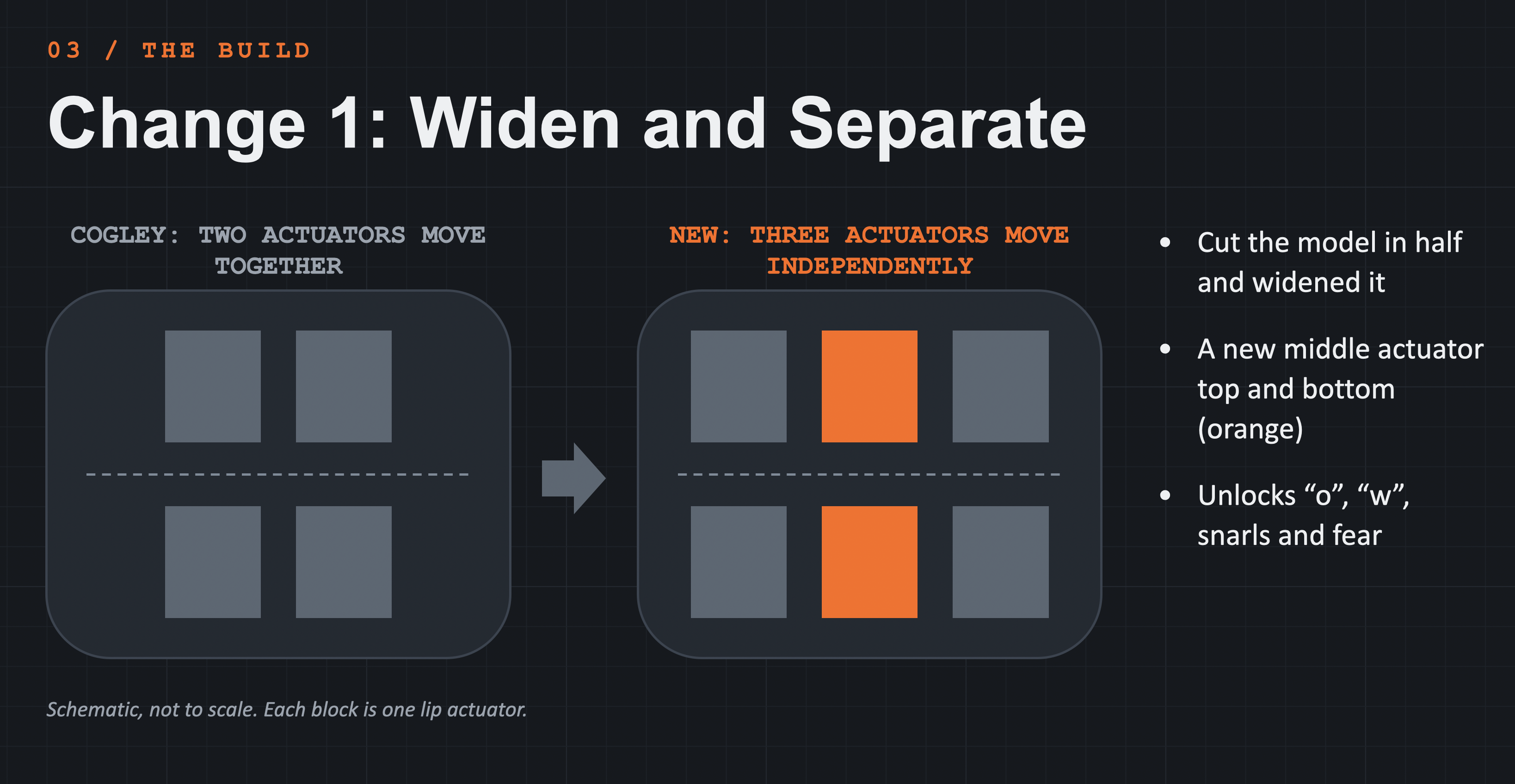}
    \caption{Simplified Illustration of Added Actuators}
    \label{fig:actuators}
\end{figure}

The simplest solution I could see was to cut the entire model in half and widen it. This would also serve to allow room for a middle actuator on the top and bottom to be added, since Will Cogley's initial design only has two actuators on the top and bottom respectively, as seen in Fig.~\ref{fig:actuators}. These actuators function similarly to human face muscles by pulling the lips, or in this case panels, into different mouth visemes. As Will Cogley himself admitted in his video discussing the design, the amount of possible mouth shapes would be severely limited by having so few actuators \citep{cogley1}. Adding an additional actuator on the top and bottom of the mouth would allow for more visemes such as `o' or `w' to be formed, or even expressions such as snarls or fear. 

\begin{figure}[htbp!]
    \centering
    \includegraphics[width=0.9\textwidth]{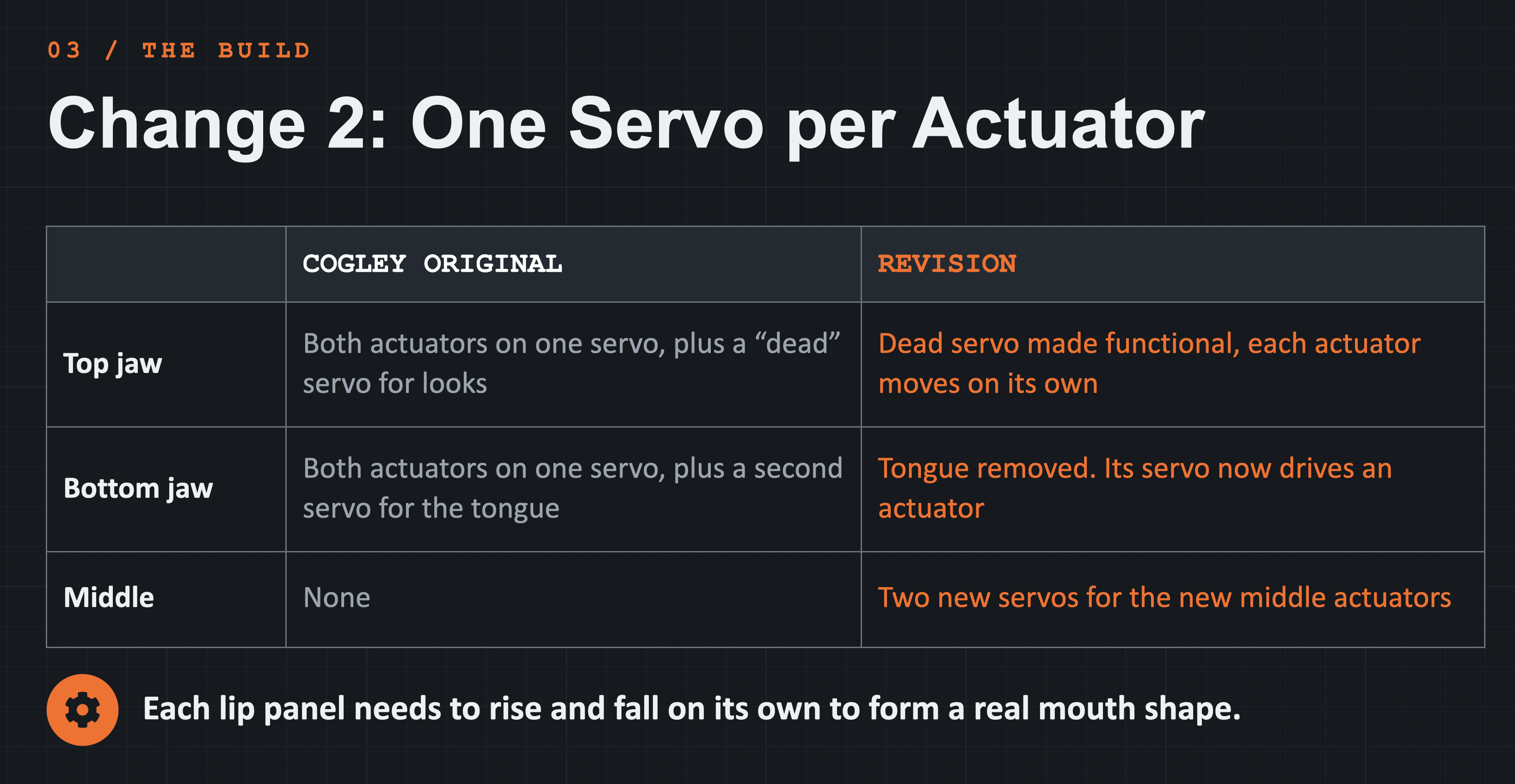}
    \caption{Graph Illustrating the Addition of Servos}
    \label{fig:servos}
\end{figure}

Another issue I needed to solve was how the actuators themselves would move. Cogley's initial design had both actuators on the top run by one servo, causing both to rise and fall simultaneously; the same applied to the bottom actuators \citep{cogley2}. This was a major issue in regards to creating convincing mouth shapes, as each piece needs to rise and fall independently in order to create the correct shape. Strangely, the original design had room already built into it for a second servo to drive each actuator independently; however, this was never utilized for the top of the mouth, but instead used to hold a ``dead servo'' for aesthetic reasons \citep{cogley2}. The jaw of the mouth used the extra servo to drive a tongue. My solution was to remove the tongue completely and relegate its servo to controlling one of the three actuators on the bottom jaw. I then replaced the aesthetic dead servo with a functioning servo on the top, and finally built into the model a place for two more servos to run the newly added middle actuators. This can be seen clearer in the graph in Fig.~\ref{fig:servos}.

\begin{figure}[htbp!]
    \centering
    \includegraphics[width=0.99\textwidth]{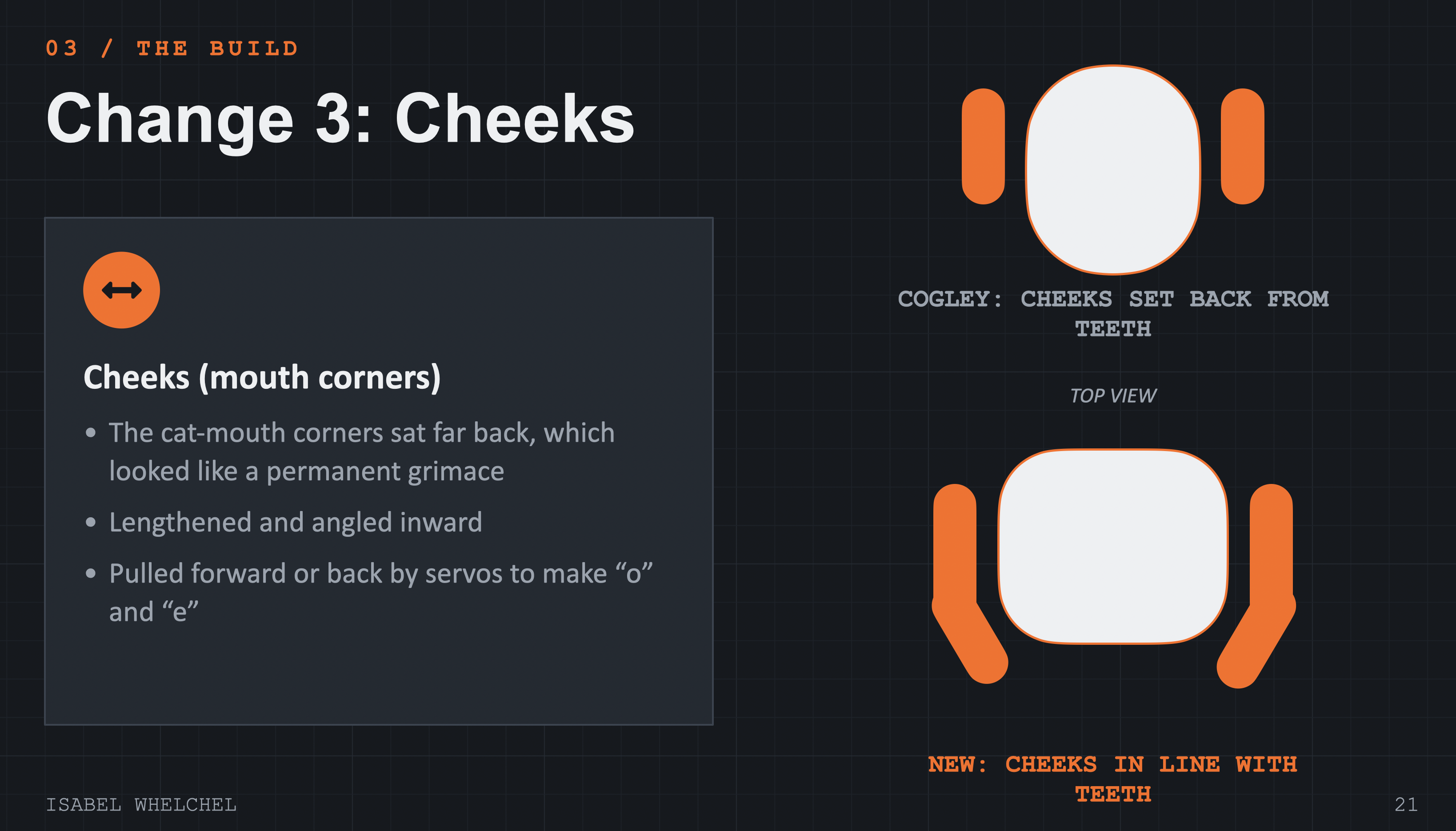}
    \caption{Top-Down Illustration of Cheek Modifications}
    \label{fig:cheeks}
\end{figure}

Up next came the cheeks, or corners, of the mouth. Again, since the original animatronic was created to mimic an animal's mouth, the corners of the mouth were set much farther back than needed for my design. This would have resulted in the mouth appearing to constantly grimace. Not only did I elongate the pieces needed to form the cheeks to reach the desired length, I also angled them inward to allow for the formation of `o' and `e' visemes when pulled forward and backward by the servos. This is best visualized in the top down diagram in Fig.~\ref{fig:cheeks}.

\begin{figure}[htbp!]
    \centering
    \begin{minipage}{0.32\textwidth}
        \centering
        \includegraphics[width=\textwidth]{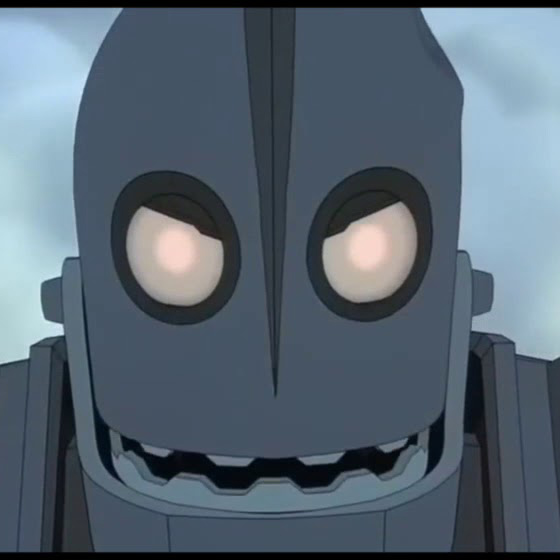}
    \end{minipage}
    \hfill
    \begin{minipage}{0.32\textwidth}
        \centering
        \includegraphics[width=\textwidth]{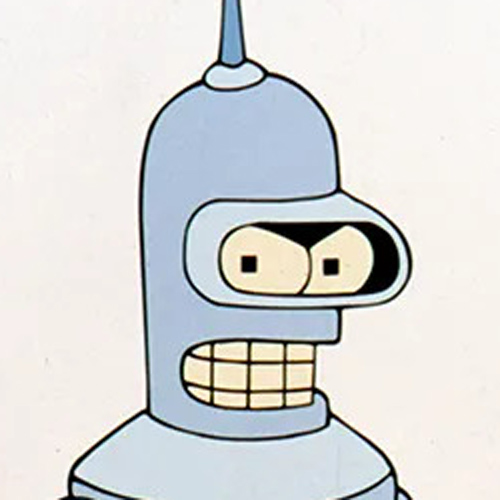}
    \end{minipage}
     \hfill
    \begin{minipage}{0.32\textwidth}
        \centering
        \includegraphics[width=\textwidth]{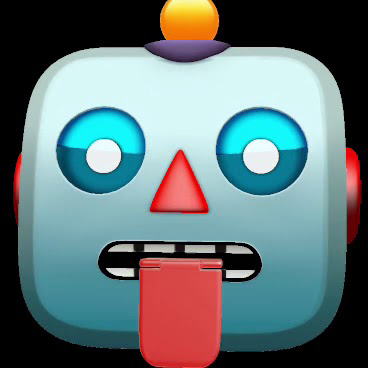}
    \end{minipage}

    \caption{Robot Teeth Inspiration}
    \label{fig:teeth}
\end{figure}

Since the model was widened, the original cat teeth would no longer fit in the model. Fortunately I had already planned for this and had incorporated my own robot teeth to go in their stead. These new teeth look similar to that of a metal bear trap and pay homage to the typical cartoon robot teeth used for robots in animation such as Bender from \textit{Futurama} or the Iron Giant as seen in Fig.~\ref{fig:teeth}. This design can also be seen in Apple's robot emoji. This tooth design was then angled into a pointed, bear-trap-like shape as a further mitigation of the Uncanny Valley, as human-like teeth on anything other than a human produce a strong sense of uncanniness. This extends beyond just robots and animatronics and can be produced from wildlife as well, such as the Sheepshead Fish.

\begin{figure}[htbp!]
    \centering
    \begin{subfigure}{0.49\textwidth}
        \centering
        \includegraphics[width=\textwidth]{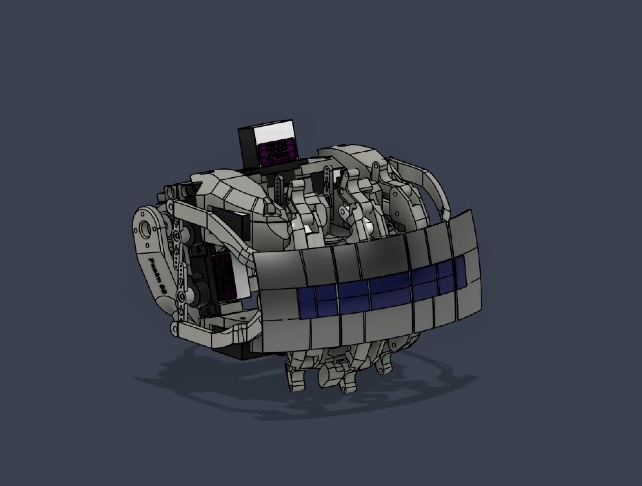}
    \end{subfigure}
    \hfill
    \begin{subfigure}{0.49\textwidth}
        \centering
        \includegraphics[width=\textwidth]{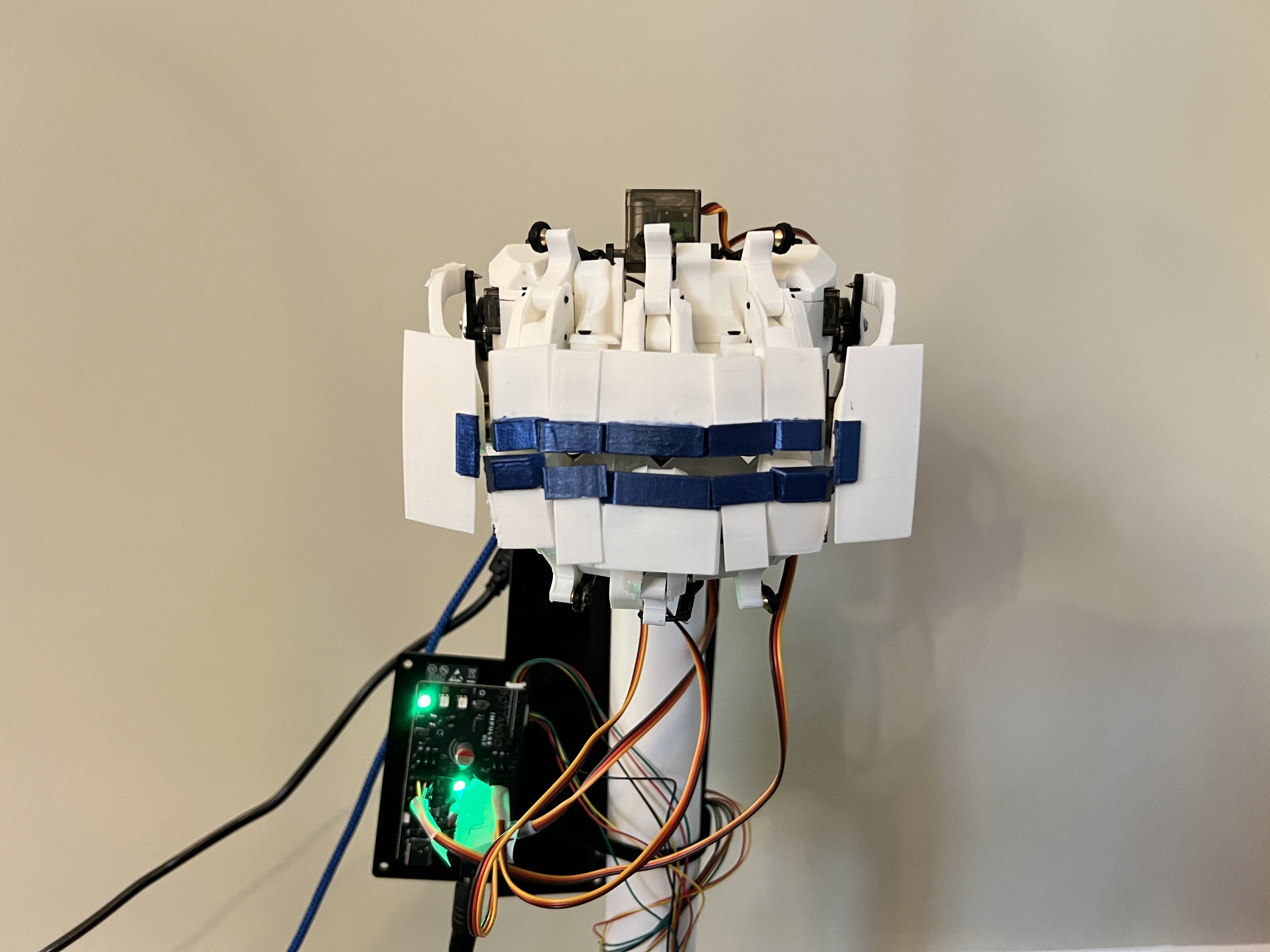}
    \end{subfigure}    
    \caption{The Finished Design}
    \label{fig:finished}
\end{figure}

Finally, holes were added to the actuators to allow for the lip panels to be attached via screws. The original plan was to try and attach the panels to a flexible band that was connected to the actuators, but a simpler solution was used. This was achieved by gluing the ``in-between'' lip panels to a flexible structure, in this case a rubber band, that would then attach to the back of the middle and side panels connected to the actuators. This would allow for the original concept of the panels being guided by a flexible chain to still function without the need for special flexible 3D printer filament. Once the final model was finished, the parts were separated, 3D printed and assembled as seen in Fig.~\ref{fig:finished}.

\subsection{Animation and control software}

 In the past, animating an animatronic has required some use of coding whether through Python, C or C++, which is what Will Cogley used to create a text-to-speech program for his animatronic mouth \citep{cogley1}. However recently, a relatively new software called Bottango was created to mimic ``the modern 3D animation workflow [bringing] familiar keyframe animation and B\'{e}zier interpolation from `screens only' to a workflow and technology stack optimized for real-world robotics'' \citep{bottango}. According to Fredric I. Parke, B\'{e}zier interpolation ``In its simplest form [...] corresponds to the key-framing approach found in conventional animation. The idea behind key-frame or key-pose animation is that the desired facial expression is specified for a certain point in time and then again for another point in time some number of frames later. A computer algorithm then generates the frames in between these key frames.'' ~\citep[143]{parke}. 

 \begin{figure}[htbp!]
    \centering
    \includegraphics[width=0.99\textwidth]{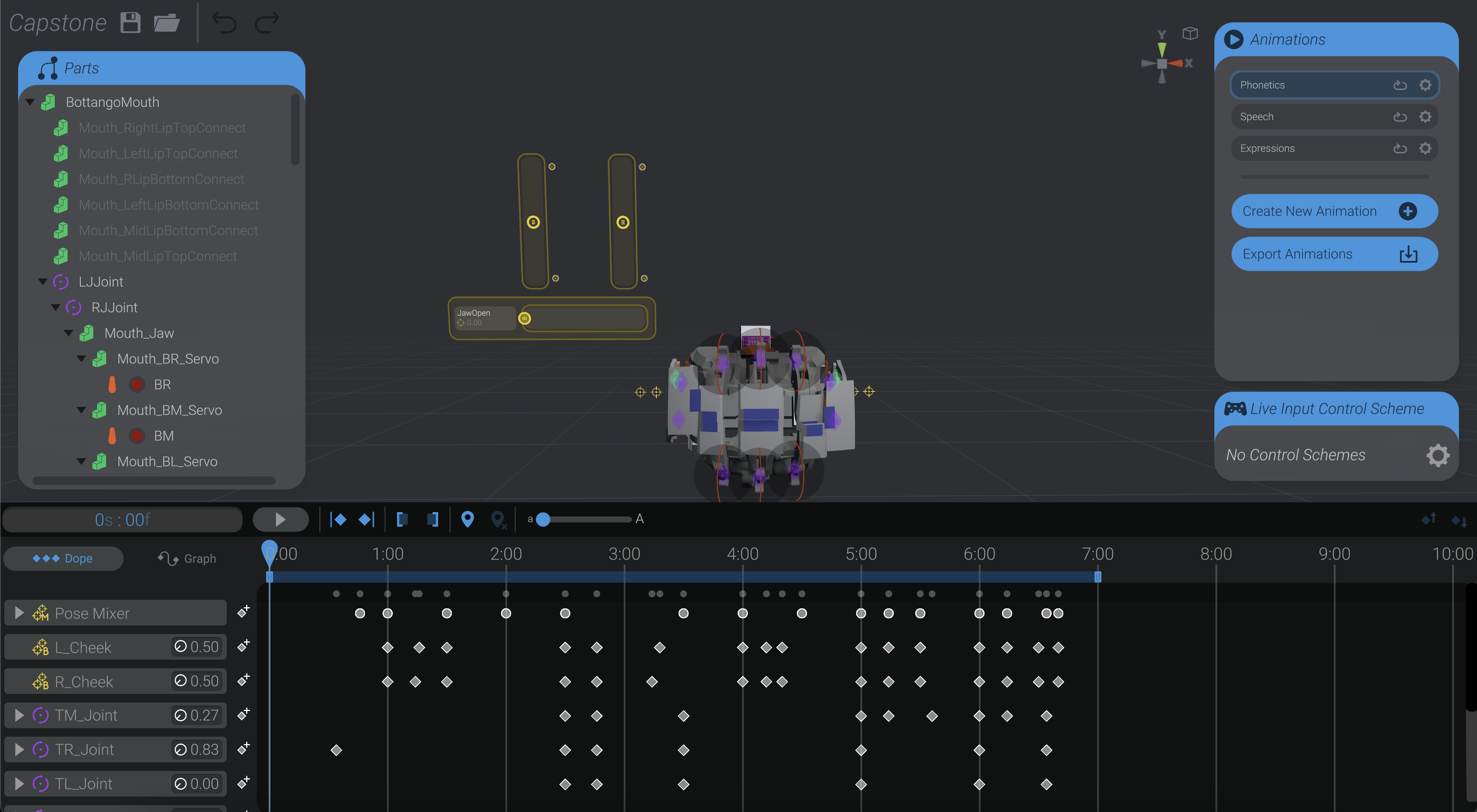}
    \caption{Bottango Interface with the Completed Mouth}
    \label{fig:bottango}
\end{figure}
 
 Since I already have plenty of experience animating with Maya's keyframe animation which Bottango is mimicking, and because my knowledge of coding is minimal at best, this would exponentially speed up my workflow and allow me to directly apply my previous animation knowledge instead of having to learn heavy amounts of coding just to animate mouth visemes.

Once inside the software, all one has to do is import a copy of their model which I had exported from Fusion, set up the specific pieces that need to move, and finally position the servos to move with the correct amount of force and appropriate direction. Once these simple steps are complete, animation of the mouth can start. An example of this can be seen in Fig.~\ref{fig:bottango}. In the image, a few additonal sliders were set up to allow for easy phoneme shape replication, such as ''ooh'' and ''eee'', as well as a simplified way of opening and closing the jaw, since each side of the jaw is run by an independent servo. Without this slider, each servo in the jaw would need to be independently animated and could run the risk of damaging the 3D printed parts if one side opened or closed before the other.

This setup is made even simpler through the use of Bottango's control boards. Rather than having to install Bottango's firmware onto an Arduino Uno and then connect the Arduino to a servo driver to run the servos, Bottango control boards are made to ``just work'' and allow the user to plug servos directly into the board itself and plug the board into the computer to start animating \citep{bottango_solar}.

\section{Evaluation and Results}

\begin{figure}[htbp!]
    \centering
    \begin{minipage}{0.32\textwidth}
        \centering
        \includegraphics[width=\textwidth]{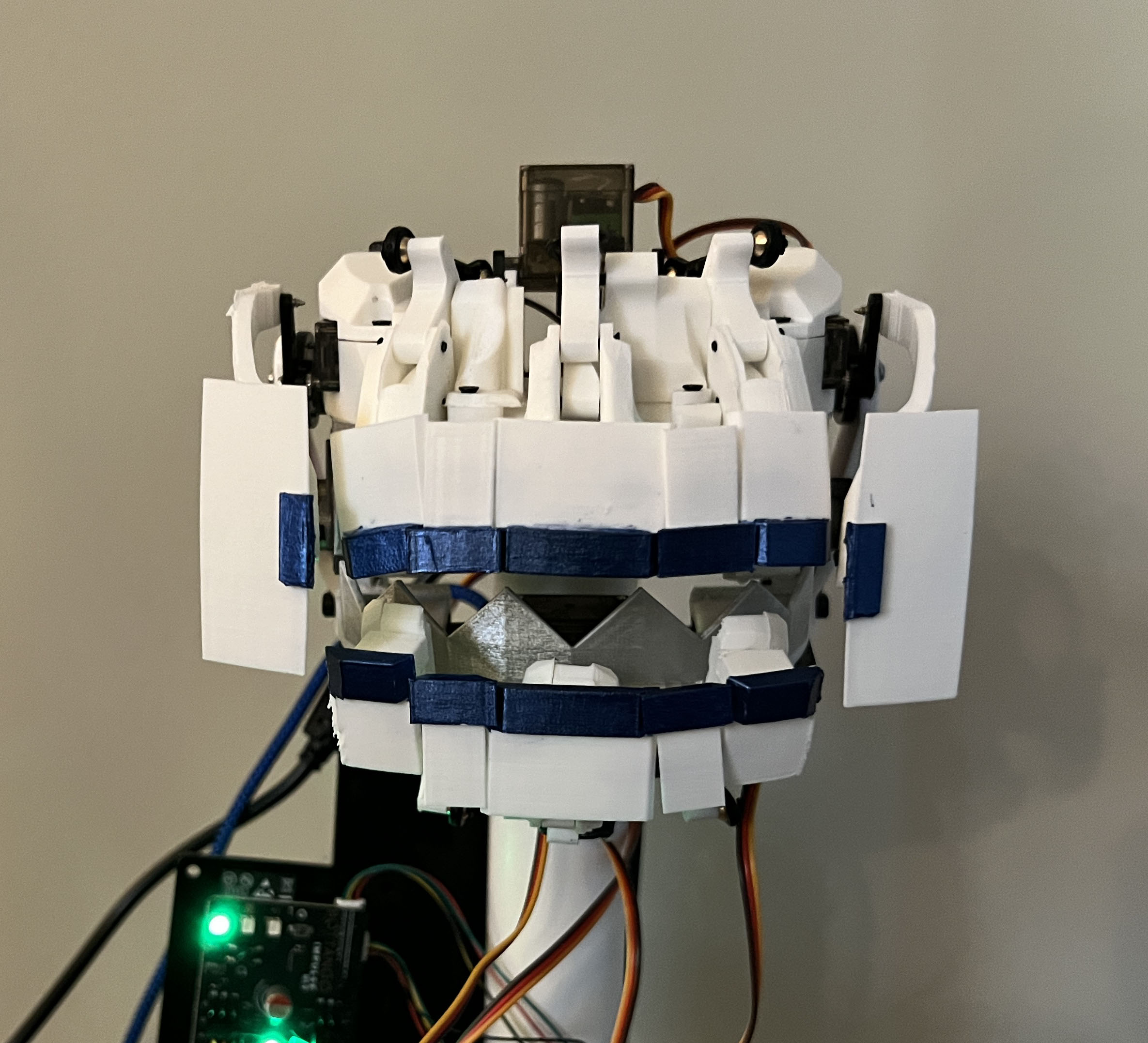}
    \end{minipage}
    \hfill
    \begin{minipage}{0.32\textwidth}
        \centering
        \includegraphics[width=\textwidth]{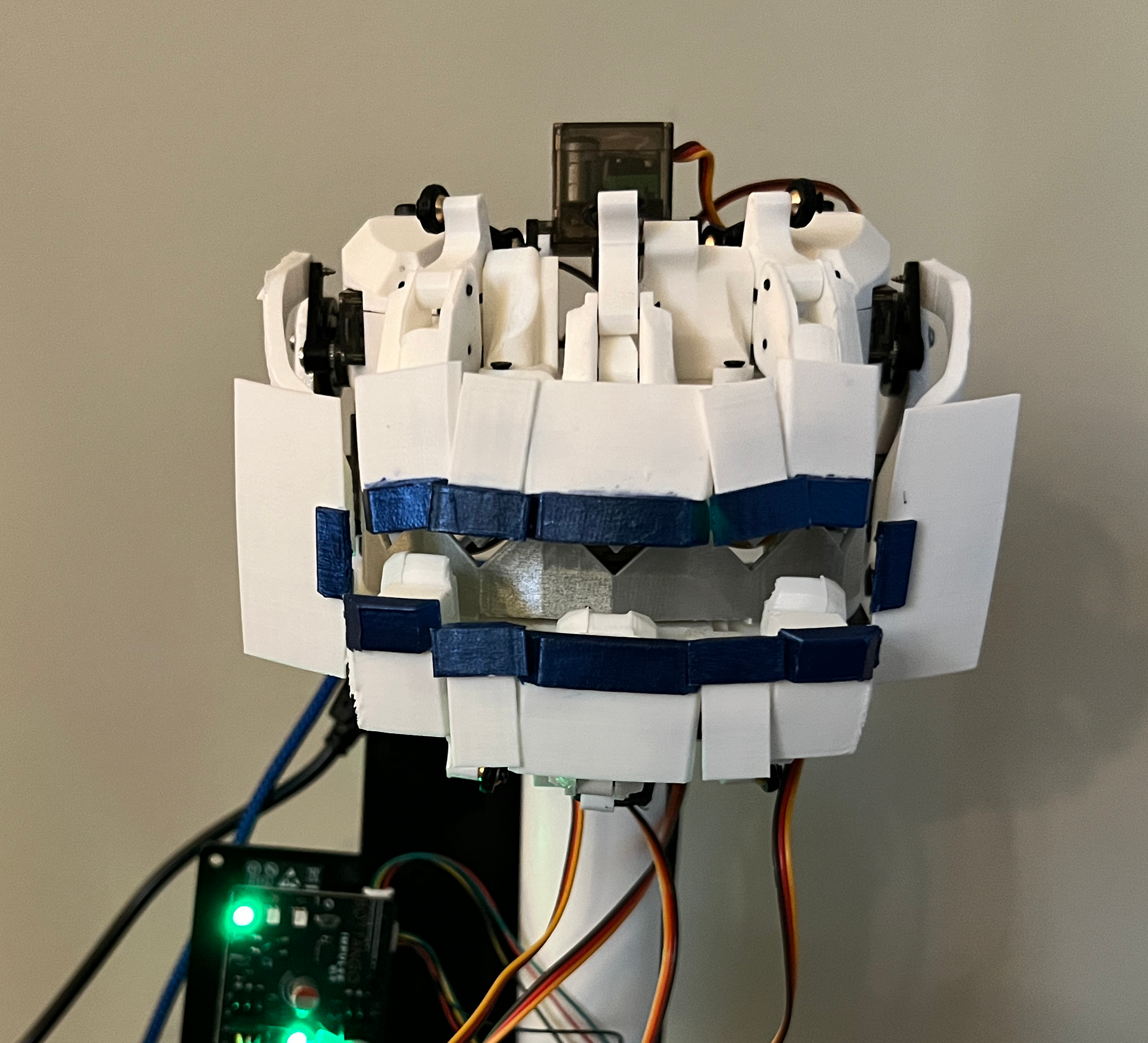}
    \end{minipage}
    \hfill
    \begin{minipage}{0.32\textwidth}
        \centering
        \includegraphics[width=\textwidth]{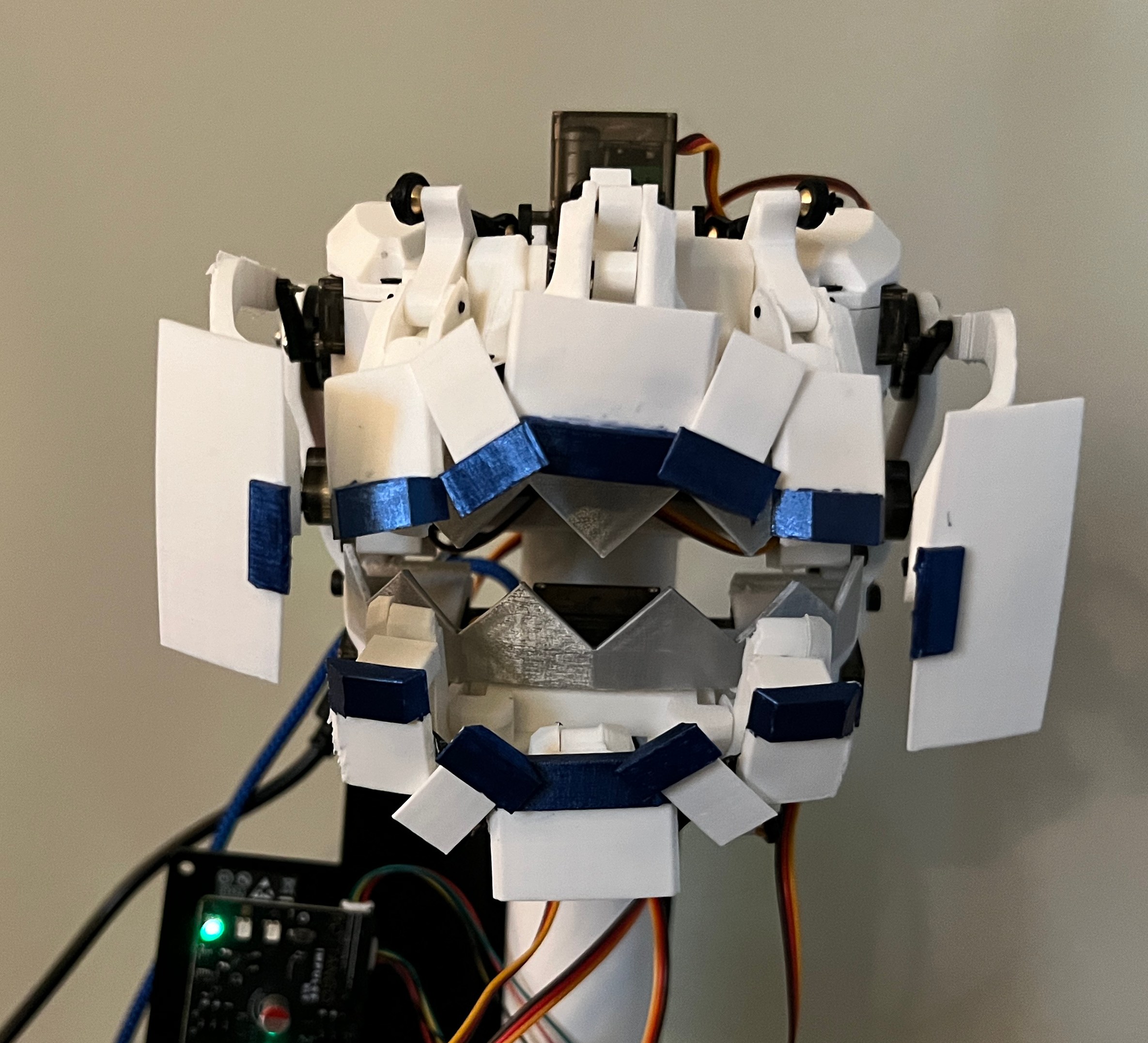}
    \end{minipage}

    \caption{Mouth shapes "aah", "eee" and "oh" starting from the left}
    \label{fig:goodvis}
\end{figure}

I began by animating and testing the mouth's ability to make visemes. If the mouth can reliably create these, then other animations such as speech, singing, and expressions will be possible as well. My animation tests included a routine that had the mouth perform expressions such as smiling, frowning, fear and anger, and a routine that had the mouth performing the english vowel visemes ``a'', ``e'', ``i'', ``o'' and ``u'', as well as independent animations for individual visemes. The easiest visemes to recreate were ``aah'' as in ``allow'', ``eee'' as in ``be'', and ``oh'' as in ``no'' as seen in Fig. \ref{fig:goodvis}. 

\begin{figure}[htbp!]
    \centering
    \begin{minipage}{0.32\textwidth}
        \centering
        \includegraphics[width=\textwidth]{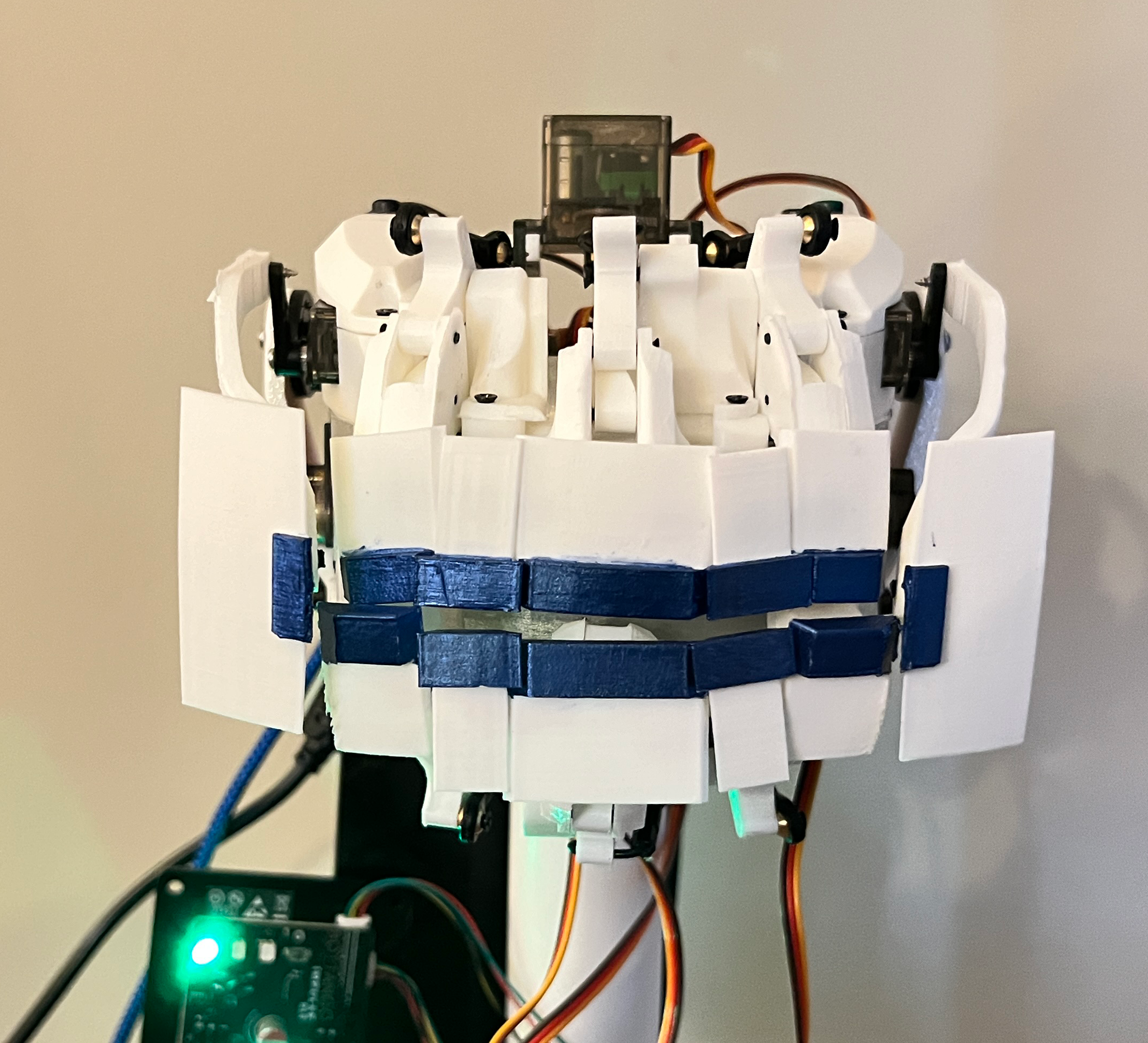}
    \end{minipage}
    \hfill
    \begin{minipage}{0.32\textwidth}
        \centering
        \includegraphics[width=\textwidth]{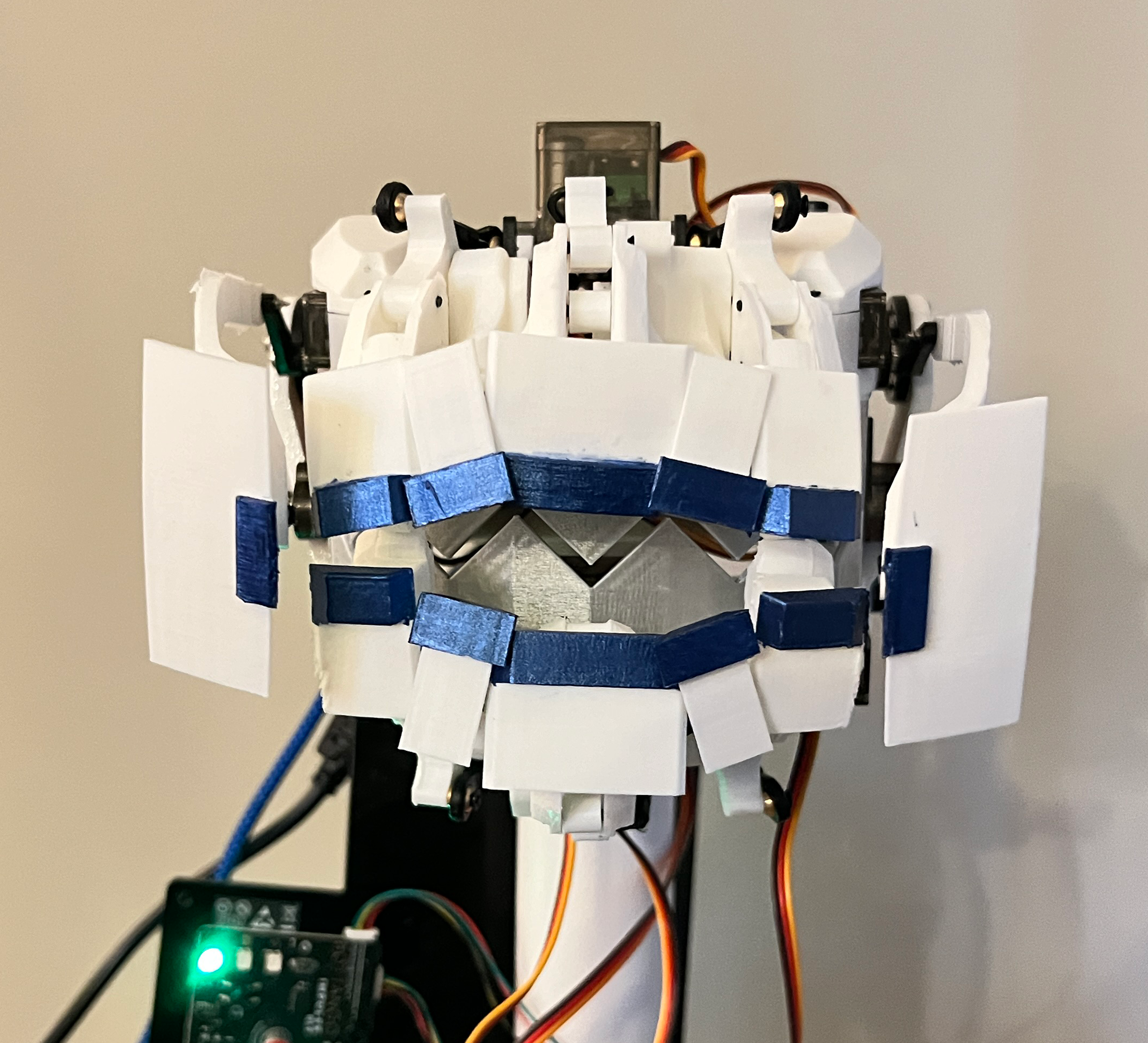}
    \end{minipage}
    \hfill
    \begin{minipage}{0.32\textwidth}
        \centering
        \includegraphics[width=\textwidth]{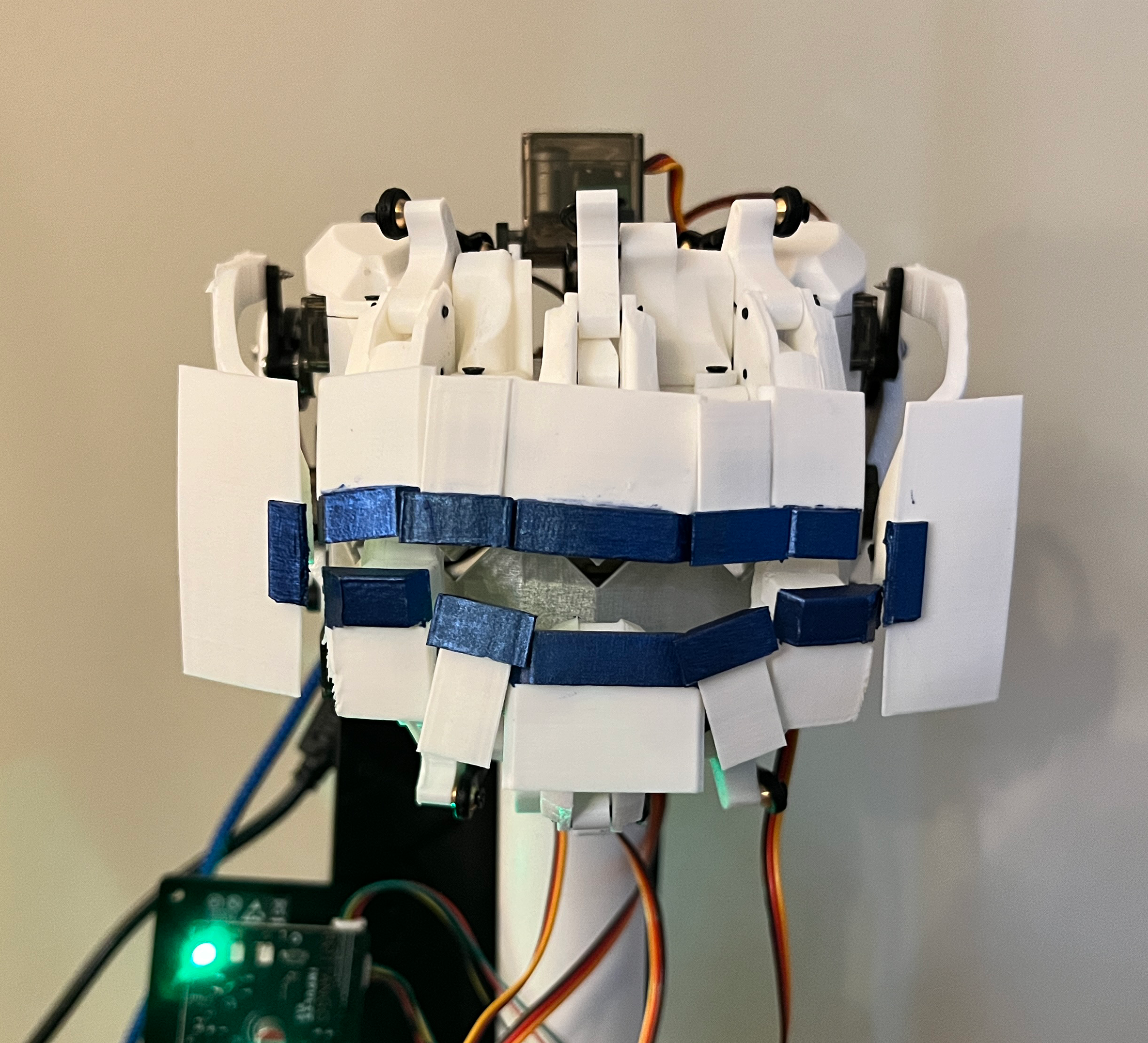}
    \end{minipage}

    \caption{Mouth shapes "mm", "ooh" and "vuh" starting from the left}
    \label{fig:badvis}
\end{figure}

The more difficult to recreate were ``mm'' as in ``mouth'', ``ooh'' as in ``oops'', and ``vuh'' as in ``move'', seen depicted in Fig. \ref{fig:badvis}. The main difficulty with ``mm'' came down the length of the panels themselves. While designing them, I hadn't accounted for any overhang and as such, the panels meet perfectly in the middle. If the panels extended past the middle, this would allow them to come together and compress into the necessary ``mm'' shape. Next with the ``ooh'' shape, the issue occurs because the top and bottom lip panels need to angle outward in order to accurately recreate the ``ooh'' shape of the human mouth. Finally, the issue with ``vuh'' had to do with the limitations of the model itself. The lip actuators were designed to only pull up and down, but to create a ``vuh'' sound, one has to pull their bottom lip inward onto their top teeth. Another set of servos would be needed to pull the bottom jaw inward to create this shape convincingly. 

\begin{figure}[htbp!]
    \centering
    \begin{minipage}{0.32\textwidth}
        \centering
        \includegraphics[width=\textwidth]{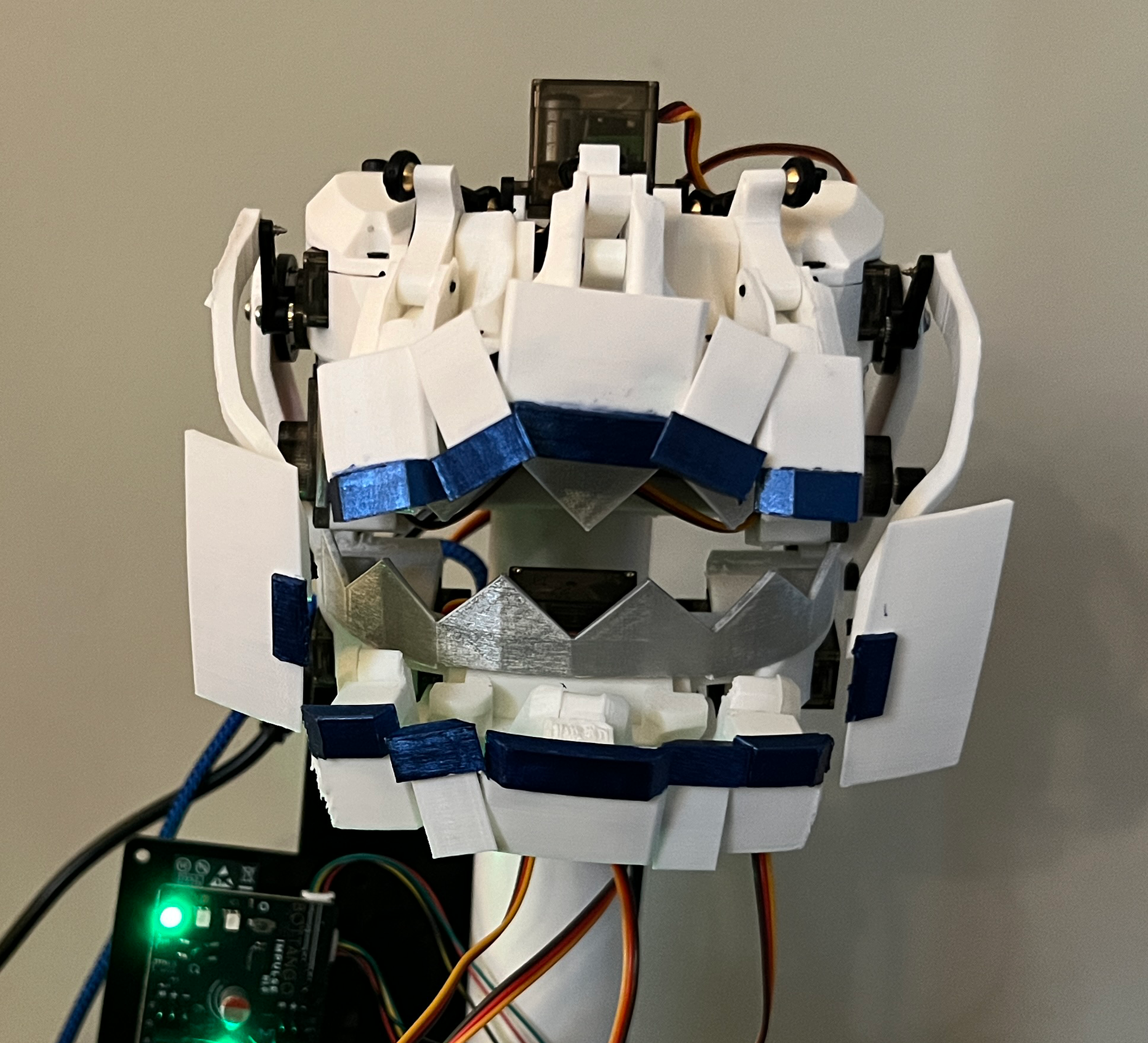}
    \end{minipage}
    \hfill
    \begin{minipage}{0.32\textwidth}
        \centering
        \includegraphics[width=\textwidth]{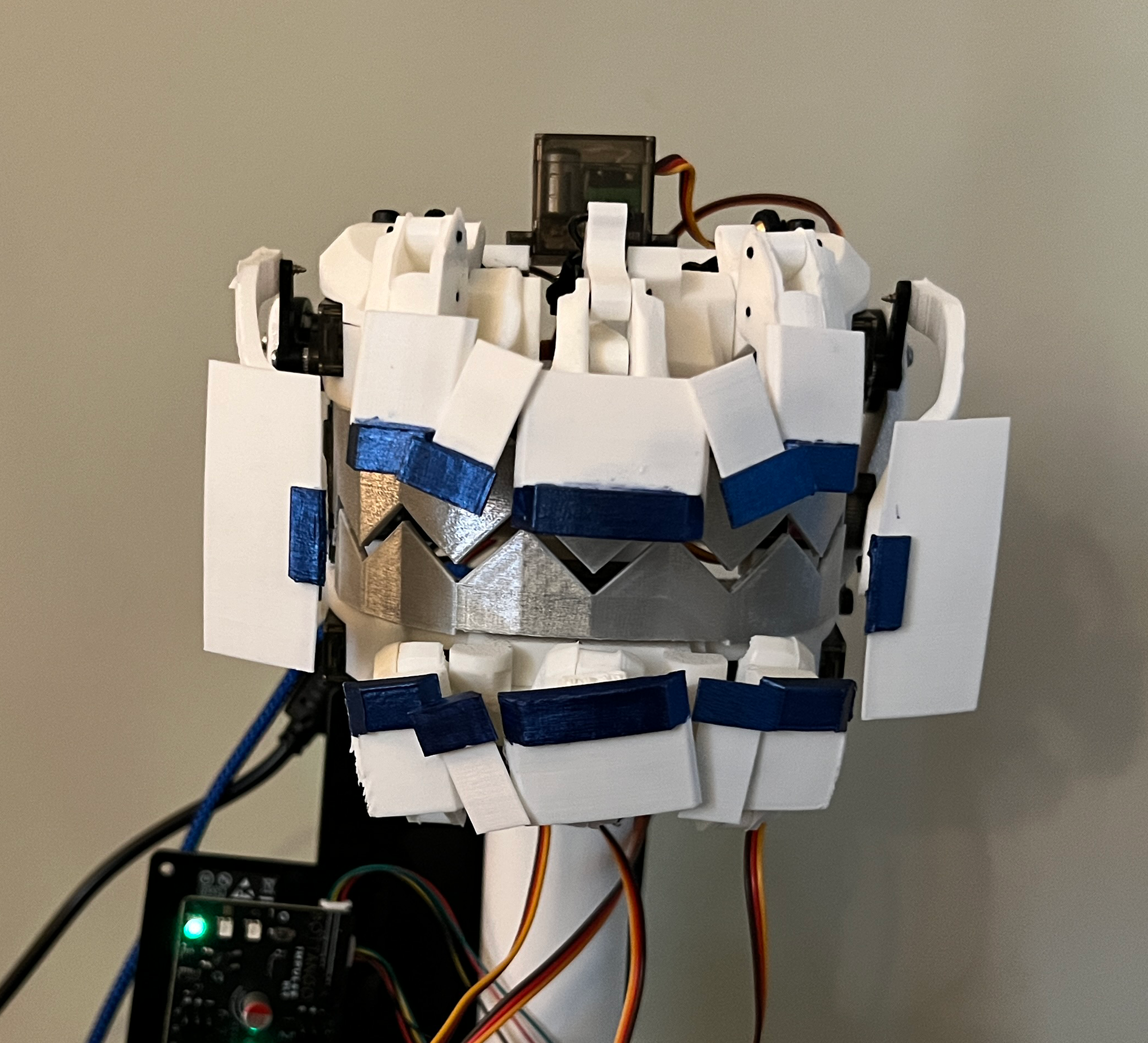}
    \end{minipage}
    \hfill
    \begin{minipage}{0.32\textwidth}
        \centering
        \includegraphics[width=\textwidth]{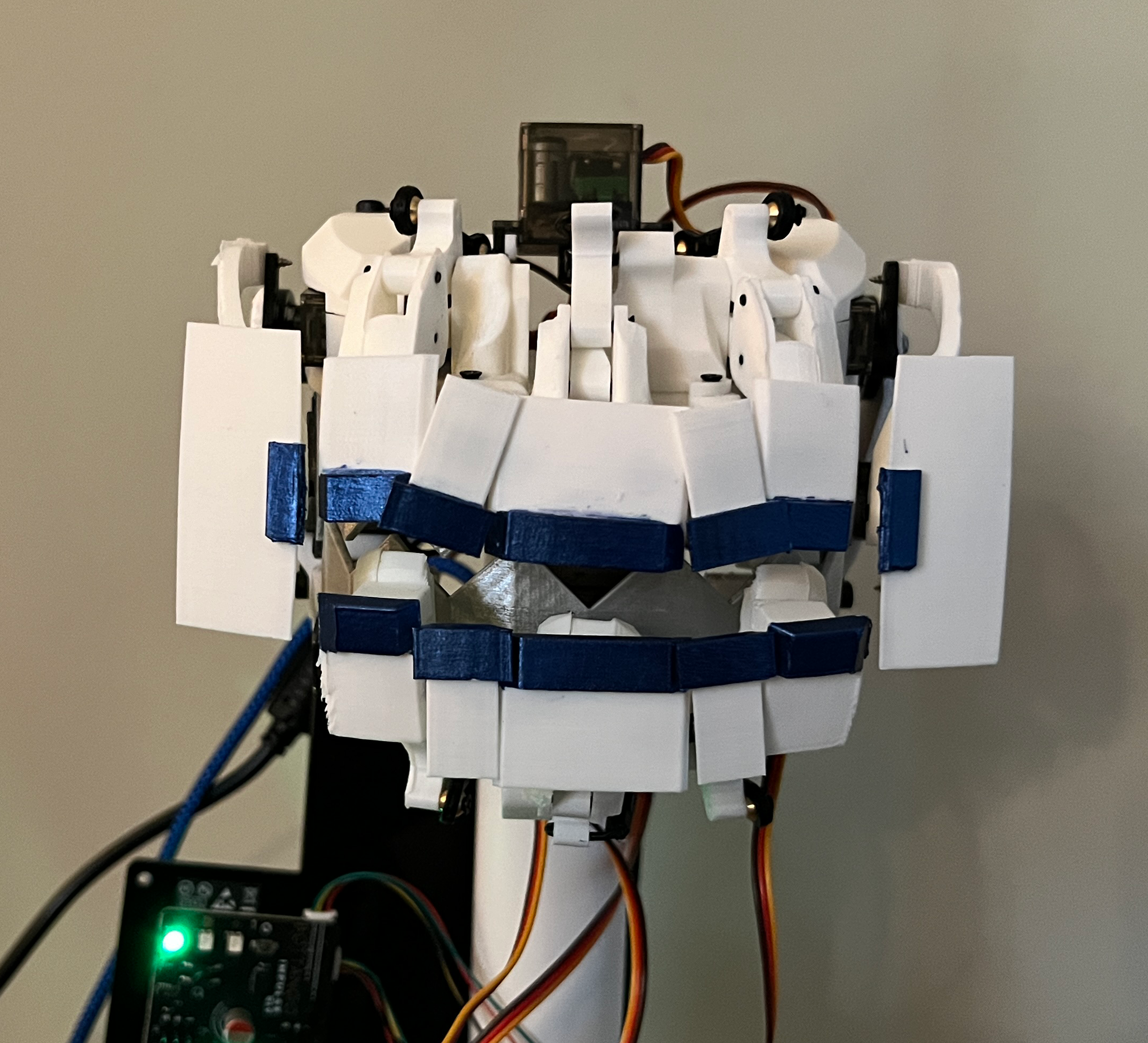}
    \end{minipage}

    \caption{Expressions, fear, anger and smiling starting from the left}
    \label{fig:expressions}
\end{figure}

Facial expressions were able to be replicated with little issue, the most successful being snarling and fear, as seen in Fig. ~\ref{fig:expressions}. The act of smiling and frowning could use improvements due to how the model was animated in Bottango. The current setup has the cheek panels able to create ``eee'' and ``oh'' visemes with the adjusting of a slider that pulls the panels back and fourth. To properly bring the cheek panels up or down to create these expressions, the cheek servos would need to be animated individually without the use of these sliders.

\section{Conclusion}

While the lack of background experience in robotics and technical limitations of the design itself may be a deterrent for some, the final outcome of the finished piece stands as proof that a character containing strictly hard surfaces can be both expressive and maintain its material accuracy. One minor setback that put the design at a disadvantage was the lack of tongue. Visemes such as ``l'' and ``th'' were still possible but looked unusual due to the missing tongue. Designing a robot tongue would have been an entirely separate endeavor that would have detracted from the main focus of this project, however I feel this could be something worth exploring in future work. 

With some minor design tweaks to the mouth panels themselves, this animatronic mouth could be fitted to any existing robot character design, whether digitally or physically. This design flexibility will open the doors for new and dynamic characters to be made not just for the screen but for live performance as well. Should the designer choose, the current bear-trap style teeth could be easily removed with just a few screws, allowing for new teeth to be created and placed in their stead.

\section{Future Work}
As my knowledge of robotics and animatronic design grows, I would love to find a solution to many of the smaller issues encountered during the animation process, specifically the less successful visemes as well as increased articulation for the lip and cheek panels. Additional servos would be required to perform some of the more difficult visemes such as with ``vuh'' and ``ooh''. Minor lip panel modifications would help with more successful ``mm'' and ``buh'' mouth shapes, as well as improve the fluidity of the panels movement as they transition between different visemes. 

I would also like to tackle the design and implementation of a material accurate robot tongue. This would be an entire project in itself and would have detracted from the main goal of the project, so for simplicity's sake, the final design does not contain a tongue. The inclusion of a tongue would help to create more convincing visemes such as ``ll'' as in ``lick'', or ``th'' as in ``thumb''. Additional servos, as well as further widening of the mouth structure itself and perhaps even a slight redesign of the teeth would be necessary to allow for the addition of a tongue. 

Small design changes to the lip panels themselves would allow for the design to be used on most any robot character with a face to attach it to. Characters such as WALL\textbullet E or \textit{Short Circuit}'s Johnny 5 would not be able to convincingly use this mouth design as their ``heads'' are comprised only of eyes, comparatively similar to a pair of binoculars attached to a neck mechanism. Any other robot character with a full head rather than just eyes should be able to incorporate the mouth design. The current mouth panel design was created with the curvature of a domed robot head in mind, so it fits quite seamlessly in the character R2-D2.

Finally, since the mouth was designed to be used on a robot character, I plan on building onto the finished animatronic to create a fully articulated robot head to be used for hobby purposes, as well as aid in the research needed for designing a robot tongue. Because the final design is both functional in the computer as well as physically, this will allow for easier character design and iteration as any changes made could then be 3D printed for the physical animatronic. This will also allow for easy component improvements in the future should the need arise.

\section*{AI Use and Authorship Disclosure}
Generative AI tools were used to assist with LaTeX formatting, PowerPoint presentation theming, and abstract generation. Specifically, ChatGPT and Grok were used for LaTeX formatting assistance, Claude was used for the initial PowerPoint theme, and Grok was used to generate a draft of the abstract after the paper was completed. All descriptions of design decisions, implementation details, experimental observations, and conclusions were written, reviewed, and verified by the author. No unperformed experiments, measurements, or references were presented as factual results.

\section*{Acknowledgments and Attribution}

Of course, all glory, honor and praise belongs to Jesus Christ, without whom I'd be lost. The right jaw linkage of the final mouth design is inscribed ``Psalm 98'', which is as follows; ``Sing a new song to the Lord, for He has done wonderful deeds. His right hand has won a mighty victory; His holy arm has shown His saving power!''.
\\
\\
I'd like to thank my wonderful Capstone Committee members Dr. Ergun Akleman, Dean Tim McLaughlin and Professor Jason O'Kane for their support, guidance and patience.
\\
\\
Many thanks to my father and mother, Carl and Elizabeth Whelchel. Thank you for the emotional and financial support, and for believing in me from the very beginning. 
\\
\\
To Dan Tully; thank you for the laughs, the late night ideas and of course the friendship. I can't imagine my life without you in it.
\\
\\
Thank you to Professors Barbara Klein and Emily Bujnoch for challenging my ideas and pushing me in the right direction. Your guidance and questions forced me to view things in a new light, and this project would not have been the same without it.
\\
\\
Special thanks to Will Cogley for making his open-source animatronic designs freely available, this was an enormous help not only for time-efficency but for reigniting a long forgotten passion for robotics and how things work. Of course I will give back to the community just as you have.
\\
\\
The overall curvature of the lip panels on the animatronic mouth were inspired and designed around the dome geometry of the R2-D2 character created by George Lucas and Industrial Light \& Magic. The final design is an original mechanical interpretation created for educational purposes.

\bibliographystyle{plainnat}
\bibliography{references}
\end{document}